# Swarm Robotics through Distributed Swarm Cognition

*Luoyin Zhao*[1], *Sri Arjun Senthil*[2], *Raye Chen-Hua Yeow*[2]*

[1]College of Intelligent Systems Science and Engineering, Harbin Engineering University, China

[2]Department of Biomedical Engineering, National University of Singapore, Singapore

**Correspondence:** Raye Chen-Hua Yeow, rayeow@nus.edu.sg, sri_arjun@nus.edu.sg

**Funding:** National Research Foundation under the Weather Science Research Programme (NRF000577-01)

**Abstract:** Robot swarms increasingly combine distributed perception, decision making, and learning, yet how these capabilities interact to generate collective cognition remains insufficiently articulated. This work proposes distributed swarm cognition as a unifying perspective, defined as the collective acquisition, integration, transformation, and use of information through interactions among embodied robots. The proposed architecture integrates environmental and embodiment boundary conditions, a recurrent sensing–communication–coordination–action–learning–adaptation loop, and mission-oriented collective outcomes. Within this loop, local observations contribute to task-relevant collective states and decisions, actions reshape subsequent observations and interactions, and experience supports learning and adaptation. Environmental uncertainty, morphology, sensing, communication, actuation, computation, and energy jointly determine the information accessible and the actions feasible. The conceptual boundary distinguishes collective cognition from coordination alone: local information should influence collective states or decisions, whereas explicit global representations and learning are not universal prerequisites. Through this perspective, the review connects classical swarm methods with emerging distributed artificial intelligence and identifies challenges in representation consistency, generalization, persistent operation, and verifiable safety. This synthesis provides a common basis for understanding and designing adaptive, scalable, and trustworthy robot swarms.

# 1. Introduction

The history of robotics has largely been shaped by the pursuit of increasingly capable individual machines. Advances in sensing, computation, artificial intelligence, and mechatronics have enabled robots to perform increasingly sophisticated tasks, ranging from autonomous driving and warehouse logistics to precision agriculture, surgical assistance, and planetary exploration. Despite these remarkable achievements, many real-world problems remain fundamentally difficult for a single robot to solve. Large-scale environmental monitoring, persistent surveillance, distributed inspection, disaster response, search and rescue, and autonomous construction often require simultaneous operation over wide spatial and temporal scales while maintaining robustness to uncertainty, failures, and dynamic environments[1,2]. In such scenarios, increasing the complexity of an individual robot frequently leads to diminishing returns in cost, scalability, and resilience.

Nature offers a fundamentally different paradigm. Ant colonies, honeybee swarms, termite mounds, bird flocks, fish schools, and microbial communities routinely accomplish tasks that far exceed the capabilities of any individual organism. Through decentralized interactions among relatively simple individuals, biological collectives achieve robust decision making, adaptive resource allocation, efficient exploration, and resilient responses to environmental change without relying on centralized control[3–5]. These observations inspired the field of swarm intelligence, which investigates how simple local interactions give rise to complex global behaviors through self-organization, positive and negative feedback, stigmergy, and distributed decision making[6,7].

Swarm robotics emerged from these biological inspirations by translating the principles of swarm intelligence into physical multi-robot systems. Rather than constructing increasingly sophisticated individual robots, swarm robotics seeks to coordinate large populations of relatively simple robots that interact through local sensing and communication to produce robust collective behaviors[8,9]. Such systems are typically characterized by decentralization, scalability, flexibility, redundancy, and fault tolerance, making them particularly attractive for applications in hazardous, uncertain, and geographically distributed environments[10,11]. Unlike conventional multi-robot systems that often depend on centralized planning or hierarchical control, swarm robotic systems emphasize autonomous local interactions that collectively generate global functionality.

Over the past two decades, swarm robotics has matured from proof-of-concept laboratory demonstrations into an increasingly interdisciplinary research area encompassing robotics, artificial intelligence, distributed systems, network science, control theory, biology, and complex systems. Significant advances have been made in distributed coordination, collective exploration, formation control, task allocation, collective transport, distributed mapping, heterogeneous swarms, and multi-agent reinforcement learning[12–14]. At the hardware level, the availability of low-cost mobile platforms, micro aerial vehicles, underwater robots, and modular robotic systems has enabled increasingly realistic validation of swarm algorithms beyond simulation. Concurrently, advances in wireless communication, embedded computing, edge AI, and cloud robotics have substantially expanded the operational capabilities of large robotic collectives[15,16].

Despite this rapid progress, the field remains highly fragmented. Existing review articles typically organize swarm robotics according to biological inspiration, robot platforms, coordination algorithms, communication methods, or application domains[10,11]. While these perspectives provide valuable summaries, they often treat perception, communication, coordination, learning, embodiment, and mission execution as largely independent components. As a consequence, readers obtain comprehensive taxonomies of algorithms but comparatively little understanding of the fundamental principles that transform numerous autonomous robots into an intelligent collective. The absence of a unified conceptual framework also makes it increasingly difficult to integrate recent advances in embodied intelligence, foundation models, world models, distributed learning, and heterogeneous robotic ecosystems into a coherent scientific narrative.

A similar evolution has occurred in the broader field of artificial intelligence. Traditional AI research frequently categorized algorithms according to individual techniques, whereas contemporary perspectives increasingly view intelligence as a continuous perception, reasoning, learning, and action cycle embedded within an environment. Robotics has likewise shifted from purely algorithmic descriptions toward embodied intelligence, recognizing that cognition emerges through continuous interactions among morphology, sensing, action, and environmental feedback[17]. These developments suggest that swarm robotics should likewise evolve beyond viewing collective behavior simply as distributed control or decentralized optimization.

In this review, we propose Distributed Swarm Cognition as a unifying perspective for swarm robotics. Rather than viewing a swarm merely as a collection of cooperating robots, we characterize a swarm as a distributed cognitive system in which sensing, communication, coordination, action, learning, and adaptation collectively form a continuous information-processing loop distributed across many physically embodied agents. Intelligence therefore does not reside within any individual robot. Instead, cognition emerges from repeated interactions among robots, their embodiments, and the environment across multiple spatial and temporal scales.

This perspective extends existing concepts of swarm intelligence by explicitly emphasizing cognition rather than behavior. Whereas swarm intelligence primarily seeks to explain how local interaction rules generate emergent collective behaviors, distributed swarm cognition focuses on how information is acquired, shared, interpreted, acted upon, and continuously refined throughout the swarm. The resulting framework naturally accommodates classical behavior-based swarm algorithms while also integrating recent developments in distributed perception, graph neural networks, multi-agent reinforcement learning, foundation models, semantic communication, embodied AI, and lifelong adaptation within a single conceptual architecture[18,19].

The central organizing principle of this review is the Swarm Cognition Loop, which consists of six interconnected cognitive processes: Sense, Communicate, Coordinate, Act, Learn, and Adapt. These processes operate continuously within two overarching constraints. First, embodiment determines how individual robots perceive, move, manipulate, communicate, and consume energy. Second, the environment provides both opportunities and constraints that shape collective behavior. Mission objectives define the desired outcomes, while cognition emerges through repeated interactions between these components. This framework provides a systems-level perspective that connects traditionally separate research areas into a unified model of distributed intelligence.

Organizing swarm robotics around cognition rather than isolated algorithms offers several important advantages. First, it provides a common language for comparing diverse robot platforms, including ground, aerial, underwater, soft, modular, and microrobotic swarms. Second, it enables emerging AI methodologies to be interpreted as enhancements to different stages of the cognition loop rather than as isolated algorithmic advances. Third, it naturally connects engineering design with biological principles by emphasizing continuous perception-action cycles instead of static behavior libraries. Finally, it offers a forward-looking framework that remains applicable as robot collectives evolve toward increasingly autonomous, heterogeneous, and AI-enabled ecosystems.

Accordingly, this review makes four primary contributions. First, we introduce Distributed Swarm Cognition as a unifying conceptual framework for understanding swarm robotics through distributed cognitive processes rather than isolated coordination algorithms. Second, we reorganize the existing literature according to the six stages of the Swarm Cognition Loop, integrating embodiment, communication, coordination, learning, and adaptation into a coherent architecture. Third, we synthesize recent advances spanning classical swarm robotics, distributed artificial intelligence, multi-agent learning, embodied intelligence, and foundation-model-enabled robotic systems. Finally, we identify the major scientific and engineering challenges that must be addressed to realize the next generation of intelligent, adaptive, trustworthy, and general-purpose robot swarms.

By reframing swarm robotics as a science of distributed cognition, we aim to provide a conceptual foundation that unifies past achievements, contextualizes present advances, and guides future research toward increasingly capable autonomous robotic collectives.

The remainder of this work is organized around the conceptual foundations, functional processes, and system-level implications of distributed swarm cognition. Section 2 traces the transition from swarm intelligence to swarm cognition and establishes its operational definition and conceptual boundaries. Section 3 presents the proposed cognitive architecture, linking boundary conditions, the recurrent cognition loop, and collective outcomes. Section 4 examines how environmental conditions and robot embodiment constrain and enable collective information processing and action. Sections 5–8 follow the cognition loop: Section 5 examines how sensing and communication transform local observations into collective perception; Section 6 reviews collective decision making and task organization; Section 7 connects collective decisions to physical execution and mission accomplishment; and Section 8 examines collective learning and adaptation over time. Section 9 addresses robustness, safety, security, and verification as requirements for trustworthy swarm cognition. Section 10 integrates these perspectives and discusses the challenges and research directions toward general swarm cognition across tasks, environments, and heterogeneous embodiments. Finally, Section 11 summarizes the principal conclusions of the review.

## 2. From Swarm Intelligence to Swarm Cognition

The study of collective systems has undergone a remarkable conceptual evolution over the past four decades. Early research sought to understand how apparently simple organisms collectively produce sophisticated behaviors without centralized control. This inquiry gave rise to the field of swarm intelligence, which established that complex global organization can emerge from numerous locally interacting individuals following relatively simple rules. Since then, advances in robotics, artificial intelligence, sensing, communication, and machine learning have steadily expanded both the capabilities and the theoretical understanding of distributed systems. What began as a study of collective behavior is now evolving into a broader investigation of collective cognition, where distributed agents not only coordinate actions but also acquire, integrate, reason over, and continuously refine shared knowledge.

This progression reflects more than technological advancement. It represents a fundamental shift in how researchers conceptualize intelligence itself. Rather than viewing intelligence as residing within individual agents, modern distributed systems increasingly demonstrate that cognitive capabilities may emerge from interactions among many heterogeneous entities distributed across space and time. Understanding this transition provides the intellectual foundation for the emerging paradigm of distributed swarm cognition. Distributed Swarm Cognition refers to the collective acquisition, integration, transformation, and utilization of information across multiple embodied robots, enabling the swarm to construct shared representations, make coordinated decisions, learn from collective experience, and adapt its behavior without relying on a centralized cognitive agent.

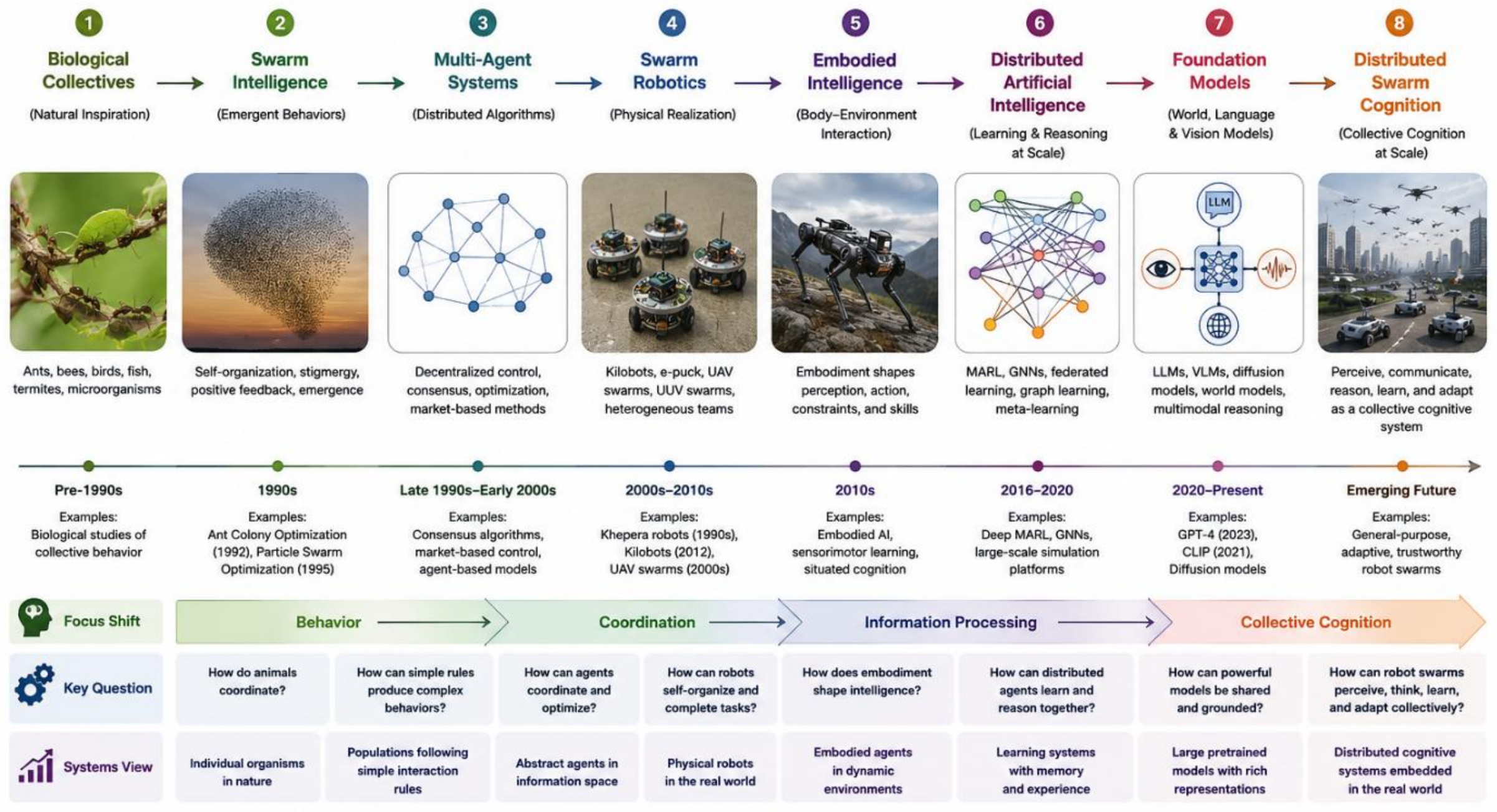

**Figure 1.** Evolution from Swarm Intelligence to Distributed Swarm Cognition. The conceptual evolution of swarm robotics from biologically inspired collective behaviors to distributed cognitive robot systems. The field has progressed from self-organized swarm intelligence and multi-agent coordination toward embodied intelligence, distributed artificial intelligence, and foundation models, culminating in Distributed Swarm Cognition, where perception, communication, coordination, learning, and adaptation emerge collectively across physically embodied robots operating in dynamic environments. The lower conceptual trajectory highlights the transition from behavior, to coordination, to information processing, and ultimately to collective cognition

## 2.1. Biological Origins of Collective Intelligence

The origins of swarm research lie in observations of biological collectives. Colonies of ants, honeybees, termites, fish schools, bird flocks, and bacterial communities exhibit coordinated behaviors that often exceed the capabilities of individual members. Despite possessing limited sensing, memory, and computational capacity, these organisms collectively perform tasks such as nest construction, resource allocation, collective migration, predator avoidance, and adaptive decision making with remarkable robustness and scalability[3–6,20].

A defining characteristic of these biological systems is the absence of centralized leadership. Coordination instead emerges through local interactions mediated by environmental cues, direct communication, or behavioral feedback. Ants deposit pheromone trails that bias future exploration, producing efficient shortest-path discovery without global maps[6]. Honeybee colonies select new nesting sites through decentralized recruitment and consensus formation, effectively integrating thousands of independent evaluations into a robust collective decision[3]. Fish schools and bird flocks achieve coherent motion by following simple local alignment and spacing rules that naturally generate globally coordinated movement[4].

These systems challenged conventional engineering assumptions that complex behavior necessarily requires centralized planning or sophisticated individual intelligence. Instead, they demonstrated that distributed interactions alone can generate highly adaptive collective behavior. These observations inspired the computational abstraction that became known as swarm intelligence.

## 2.2. The Emergence of Swarm Intelligence

During the 1990s, researchers translated biological principles into computational algorithms capable of solving optimization and coordination problems. Two seminal developments fundamentally shaped the field.

The first was Ant Colony Optimization (ACO), introduced by Dorigo and colleagues, which models indirect communication through virtual pheromone deposition to solve combinatorial optimization problems such as routing and scheduling[21]. Candidate solutions reinforce successful search trajectories, allowing populations of simple agents to collectively discover near-optimal solutions through positive feedback and evaporation dynamics.

The second was Particle Swarm Optimization (PSO), proposed by Kennedy and Eberhart, which abstracts flocking behavior into a population-based optimization algorithm[22]. Individual particles iteratively update their trajectories according to both personal experience and neighboring information, enabling efficient exploration of complex search spaces.

These algorithms established several principles that would become central to swarm intelligence: (1) decentralized control, (2) local interactions, (3) positive and negative feedback, (4) self-organization, (5) emergence, (6) robustness through redundancy, and (7) scalability with population size.

Importantly, intelligence in these systems was defined primarily by collective behavior. Success was measured by how effectively groups solved optimization or coordination tasks rather than how they represented, manipulated, or reasoned about knowledge.

## 2.3. From Algorithms to Physical Robot Swarms

The next major transition occurred when swarm principles moved from simulation into the physical world. Advances in sensing, embedded computing, wireless communication, and autonomous navigation enabled large populations of robots to interact directly within dynamic environments.

Robot swarms inherited the decentralization principles of swarm intelligence while introducing additional physical constraints. Unlike software agents, robots must contend with uncertainty arising from sensing noise, communication limitations, localization errors, hardware failures, and environmental disturbances. Consequently, research increasingly emphasized robustness, fault tolerance, and adaptive coordination under real-world conditions[8,10,11].

Applications rapidly expanded beyond laboratory demonstrations. Robot swarms have been investigated for environmental monitoring, precision agriculture, warehouse automation, infrastructure inspection, search and rescue, planetary exploration, and disaster response. Multiple robots can distribute sensing across large spatial regions, divide labor according to task requirements, and maintain operation despite failures of individual members.

Although these systems displayed impressive coordination, the underlying computational paradigm remained largely behavioral. Most robot swarms relied on predefined controllers, finite-state machines, behavior-based architectures, or distributed optimization algorithms. Individual robots executed local rules, while emergent collective behavior accomplished global objectives. Information processing typically served behavioral coordination rather than explicit collective reasoning.

## 2.4. Embodied Intelligence and Situated Cognition

A parallel development within robotics introduced a complementary perspective. The theory of embodied intelligence emphasizes that intelligent behavior cannot be understood independently of an agent's physical body and its interactions with the surrounding environment[17,23,24].

Cognition emerges through continuous perception, action, and environmental feedback rather than internal computation alone.

Embodied robotics shifted attention from centralized symbolic reasoning toward adaptive sensorimotor interaction. Physical morphology, environmental dynamics, compliant materials, and mechanical design increasingly became recognized as computational resources that simplify control and enhance adaptability.

This perspective naturally complements swarm systems. In biological collectives, intelligence is distributed not only across individuals but also across bodies interacting with shared environments. Environmental modifications, including pheromone trails, nest structures, and physical artifacts, become external memory that supports collective computation. Such mechanisms, commonly referred to as stigmergy, blur traditional distinctions between memory, communication, and environmental interaction[25].

Embodiment therefore expanded the notion of distributed intelligence beyond algorithms, emphasizing that cognition can emerge from tightly coupled interactions among brains, bodies, and environments.

## 2.5. Distributed Artificial Intelligence and Multi-Agent Learning

While robotics emphasized embodiment, artificial intelligence advanced along a different trajectory through distributed AI and multi-agent systems. Rather than studying emergent biological behavior, distributed AI investigated how multiple autonomous computational agents cooperate, negotiate, coordinate, and solve complex tasks[26].

Subsequent advances in machine learning transformed these agents from rule-based entities into adaptive learners. Reinforcement learning enabled agents to optimize policies through interaction, while multi-agent reinforcement learning addressed cooperation, competition, communication, and coordination among many simultaneously learning agents[12,27].

Communication itself became a learnable process. Instead of relying exclusively on handcrafted protocols, neural communication architectures allowed agents to develop task-specific representations and messaging strategies. Distributed optimization, graph neural networks, differentiable communication, and decentralized policy learning further increased the sophistication of collective decision making.

Despite these advances, most distributed AI systems remained narrowly specialized. Knowledge representations were generally task dependent, communication protocols lacked semantic richness, and learned policies transferred poorly across domains.

## 2.6. Foundation Models Expand Collective Intelligence

Recent advances in foundation models have dramatically altered this landscape. Large language models, vision language models, world models, and multimodal foundation models provide agents with extensive prior knowledge acquired through large-scale pretraining[18,28–30]. Individual agents are no longer limited to reactive behaviors or narrowly trained policies. Instead, they possess increasingly sophisticated capabilities for reasoning, planning, semantic understanding, tool use, and long-horizon decision making.

This transformation has profound implications for swarm systems. First, each agent becomes substantially more capable, reducing dependence on handcrafted controllers. Second, communication evolves from transmitting low-level signals to exchanging semantically meaningful information, hypotheses, plans, and explanations. Third, heterogeneous agents possessing different sensing modalities or specialized expertise can contribute complementary knowledge to the collective. Finally, shared external memories, retrieval systems, and distributed world models allow information to persist beyond individual interactions.

Consequently, collective intelligence is no longer defined solely by coordinated movement or distributed task execution. Increasingly, it depends upon how effectively groups acquire, integrate, evaluate, and update shared knowledge.

## 2.7. Toward Distributed Swarm Cognition

These converging developments motivate a new conceptual framework: distributed swarm cognition. Traditional swarm intelligence is fundamentally concerned with behavior. It investigates how simple local interactions generate coherent collective actions such as flocking, aggregation, foraging, synchronization, or task allocation. Information processing exists primarily to support behavioral coordination.

Distributed swarm cognition shifts the primary emphasis toward collective information processing. The central question is no longer merely how groups coordinate actions, but how distributed agents collectively perceive their environments, construct shared representations, reason under uncertainty, learn continuously, form consensus, adapt knowledge over time, and make increasingly intelligent decisions.

Under this perspective, individual robots, sensors, edge devices, cloud services, digital twins, and foundation models become components of a distributed cognitive architecture. Intelligence emerges through continual interactions among perception, communication, memory, reasoning, learning, and action that are distributed across the entire swarm rather than localized within individual agents.

This distinction mirrors the historical evolution of neuroscience from studying reflexive behavior toward understanding cognition. Behavior remains the observable outcome, but cognition encompasses the internal processes that generate intelligent adaptation. Similarly, swarm intelligence describes what distributed systems do, whereas swarm cognition seeks to explain how distributed systems collectively think.

This review adopts distributed swarm cognition as a unifying framework that integrates embodied robotics, distributed artificial intelligence, collective intelligence, foundation models, and networked autonomous systems. We envision future robot swarms as distributed cognitive organisms whose primary capability lies not only in coordinated action, but also in their ability to continuously acquire, synthesize, and exploit shared knowledge across heterogeneous physical and digital agents.

## 2.8. Definition and Conceptual Boundary of Distributed Swarm Cognition

Distributed swarm cognition refers to the capacity of multiple embodied robots continually to acquire, integrate, and use information collectively through decentralized or partially decentralized interactions. It emerges from the coupling among individual robots, their interactions, and the environment, allowing locally acquired information to contribute to swarm-level understanding, decision making, and action. Cognition therefore resides in the collective system rather than in any individual robot or central computational unit.

Distributed swarm cognition is distinguished from general collective behavior by how information is processed and used. Collective behavior may arise when robots follow fixed local rules to produce aggregation, synchronization, formation maintenance, or task allocation. Such coordination does not necessarily require the swarm to integrate information beyond immediate local responses. Distributed swarm cognition, by contrast, requires locally acquired information to influence a task-relevant collective state or decision. This collective state need not be an explicit global map or symbolic representation; it may be encoded in distributed estimates, shared latent features, interaction patterns, or environmental modifications. Learning and adaptation further allow experience to alter subsequent collective behavior, but they represent advanced capabilities rather than universal prerequisites.

# 3. The Distributed Swarm Cognition Framework

Traditional swarm robotics has largely been organized around collections of algorithms for localization, consensus, formation control, exploration, or task allocation. While these individual capabilities have produced increasingly sophisticated robot collectives, they do not fully explain how intelligence emerges at the level of the swarm. Existing architectures often separate perception, communication, planning, and control into independent modules, thereby obscuring the recursive interactions that transform local observations into collective understanding and coordinated behavior.

We propose the Distributed Swarm Cognition Framework, a unifying perspective that interprets robot swarms as distributed cognitive systems rather than distributed control systems. In this framework, cognition is not localized within any individual robot. Instead, information is continuously generated, exchanged, integrated, acted upon, and refined across the collective through repeated interactions among robots and with their environment. Similar to biological nervous systems, intelligence emerges from repeated cycles of sensing, communication, coordination, action, learning, and adaptation rather than from centralized computation alone[10,11,31,32].

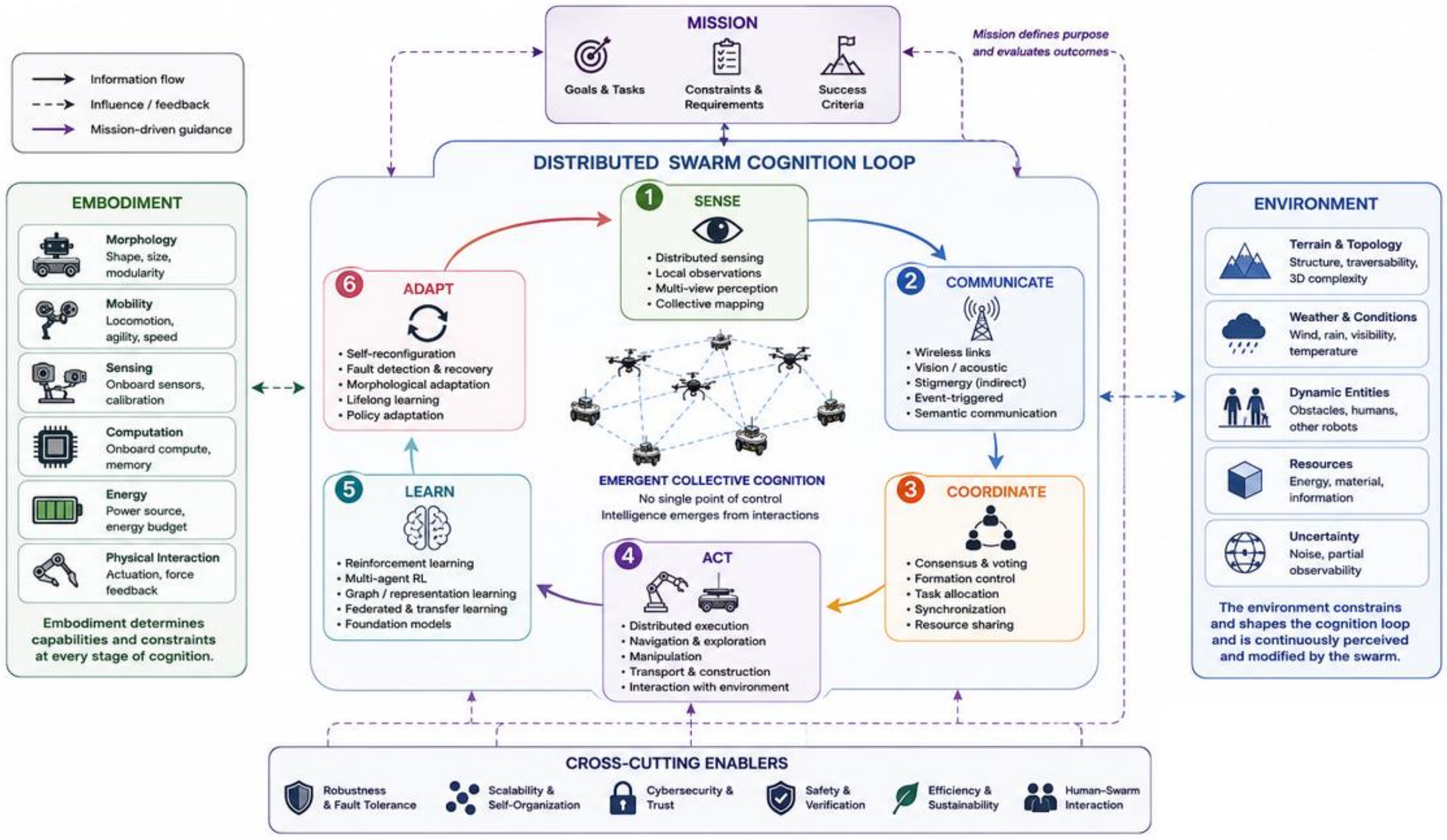

**Figure 2.** The Distributed Swarm Cognition Framework. A unified conceptual framework describing swarm robotics as a distributed cognitive system. Collective intelligence emerges through a continuous Sense–Communicate–Coordinate–Act–Learn–Adapt loop, shaped by robot embodiment and environmental constraints, while mission objectives guide collective behavior and adaptation toward autonomous, scalable, and resilient swarm intelligence

The framework comprises six cognitive processes that operate in a continuous loop under environmental and embodiment constraints, with mission objectives guiding their operation (**Figure 2**). The surrounding environment generates uncertainty and opportunities. Individual embodiments determine what information can be acquired and what physical interactions are possible. Distributed sensing constructs partial observations that are fused through communication into a shared understanding of the world. Collective coordination transforms this shared understanding into coherent decisions and distributed actions. The outcomes of these actions modify both the environment and the internal state of the swarm, producing new experiences that drive learning and long-term adaptation. The updated swarm subsequently re-enters the environment with improved collective competence, completing the recursive cognition cycle.

Unlike conventional perception–planning–control pipelines, the components interact through multiple information and feedback pathways. Learning modifies communication strategies, communication alters coordination efficiency, embodiment constrains perception, and environmental dynamics reshape the entire cognitive process. Intelligence therefore emerges from continual information circulation rather than sequential processing. **Figure 3** illustrates how information flows from local observations to collective perception, decision making, and action, with feedback informing subsequent updates.

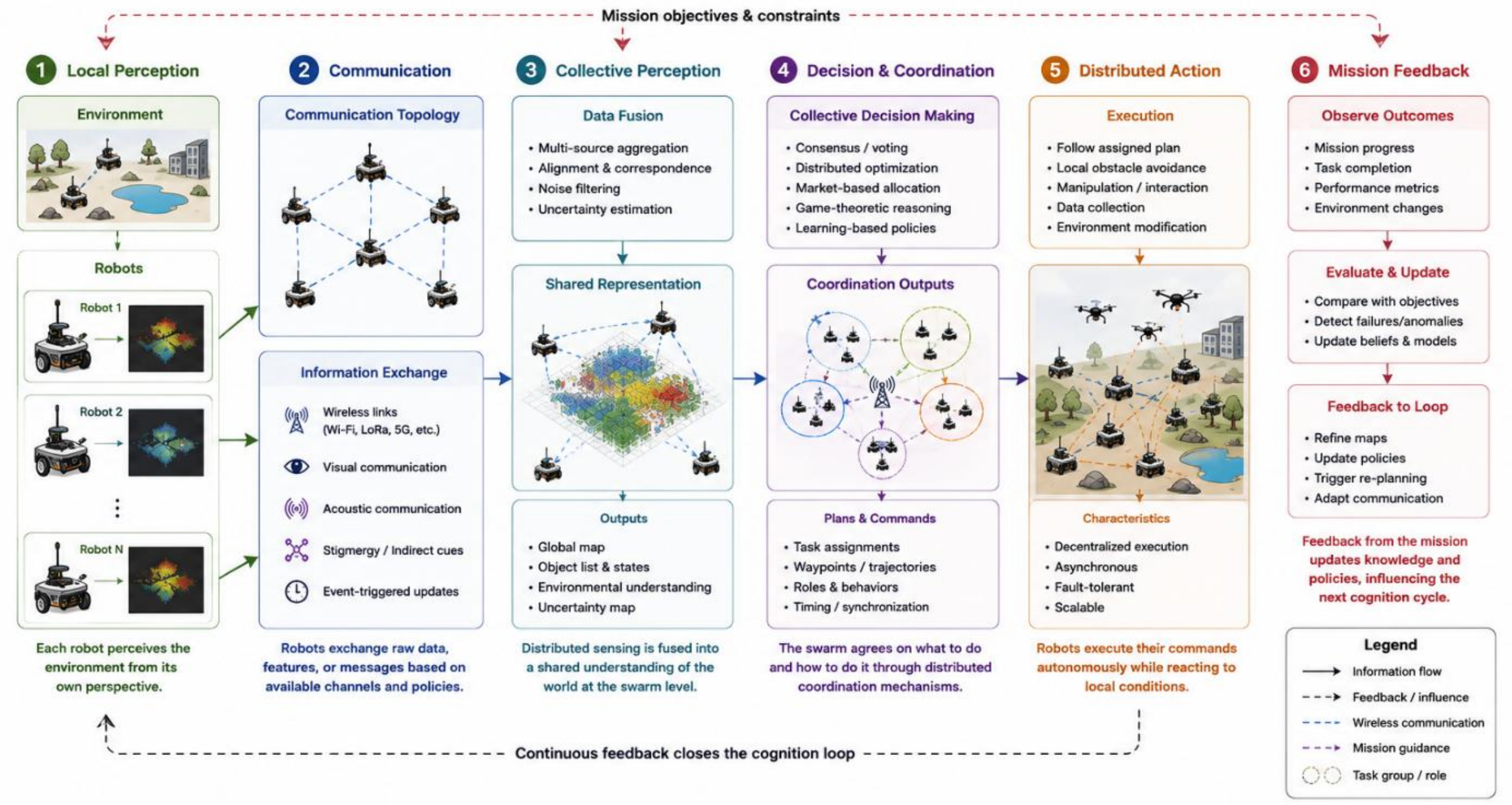

**Figure 3.** Information Flow within a Robot Swarm. Local observations are shared, fused, and transformed into collective perception, enabling distributed decision making, coordinated action, and continuous feedback. Through repeated information exchange, individual robot knowledge evolves into emergent swarm cognition without centralized control

## 3.1. Environment: Conditions for Collective Cognition

Every cognitive process begins with interaction between the swarm and its surrounding environment. Unlike structured factory settings, real-world deployment environments are dynamic, uncertain, and only partially observable. Environmental uncertainty therefore acts not merely as a disturbance but as the driving force that continually stimulates collective cognition[33,34].

Several environmental factors determine the complexity of swarm behavior. Terrain influences locomotion efficiency and sensing quality. Uneven ground, dense vegetation, underwater currents, or urban obstacles restrict robot mobility and alter communication connectivity. Weather conditions such as rain, wind, fog, snow, and illumination directly affect sensing performance, localization accuracy, and energy consumption[35].

Dynamic obstacles introduce additional temporal uncertainty. Humans, vehicles, animals, and other autonomous agents continuously modify navigable space, requiring online replanning and adaptive coordination. Likewise, the spatial and temporal distribution of resources, including energy stations, charging infrastructure, communication relays, or task locations, changes throughout deployment, requiring the swarm to balance exploration with exploitation[36].

Importantly, the environment is not merely observed. Swarms actively modify their surroundings through construction, transportation, surveillance, mapping, or environmental monitoring. Consequently, the environment functions both as an input and as a continuously evolving memory that shapes subsequent collective behavior.

## 3.2. Embodiment: Physical Capabilities and Constraints

Cognition cannot exist independently of physical embodiment. Every robot experiences the world through its morphology, sensors, actuators, computational resources, and energy constraints. These physical characteristics fundamentally determine the information available to the swarm and the actions it can perform[23,37].

Robot morphology influences locomotion, dexterity, sensing coverage, and environmental accessibility. Ground vehicles excel on structured terrain but struggle with obstacles. Aerial robots provide rapid global observation but suffer from limited endurance. Legged robots navigate irregular environments while consuming considerably more energy. Soft robots offer compliant interaction and safe manipulation in confined spaces but often sacrifice speed and payload capacity[38].

Energy represents another fundamental constraint. Battery capacity limits mission duration, sensing frequency, communication bandwidth, onboard computation, and mobility.

Consequently, energy-aware swarm algorithms increasingly integrate task allocation, routing, communication scheduling, and charging behaviors into a unified optimization framework[39].

Embodiment also determines computational capability. Recent advances in edge artificial intelligence enable onboard execution of increasingly sophisticated perception and decision-making algorithms. However, computational heterogeneity remains common, requiring collaborative processing across robots with different hardware capabilities[40].

Physical interaction with the environment further extends collective cognition. Contact sensing, manipulation, cooperative transportation, and environmental modification generate additional information unavailable through remote observation alone. Embodiment therefore acts as the physical substrate through which distributed cognition becomes possible.

### 3.3. Sense: Constructing Collective Perception

No individual robot possesses complete knowledge of its environment. Each acquires only local, noisy, and incomplete observations constrained by sensing range, occlusion, viewpoint, and hardware limitations. Collective perception emerges by integrating these fragmented observations across multiple robots[41].

Distributed sensing enables simultaneous observation from diverse viewpoints, increasing spatial coverage while reducing uncertainty. Multi-view perception combines heterogeneous measurements from cameras, LiDAR, radar, acoustic sensors, inertial units, and environmental sensors to construct richer representations than any individual platform could obtain independently[42].

These observations are progressively integrated into collective maps. Simultaneous localization and mapping has evolved from single-robot implementations toward collaborative multi-robot SLAM systems capable of constructing globally consistent representations through distributed optimization[43].

Shared perception extends beyond geometric mapping. Semantic scene understanding allows swarms to recognize objects, estimate terrain traversability, identify hazards, and infer task-relevant context. Rather than exchanging raw sensor streams, robots increasingly share high-level semantic information that reduces communication overhead while preserving decision-relevant knowledge[19,44].

Collective sensing therefore transforms fragmented local observations into distributed environmental awareness, providing the informational foundation for higher-order swarm cognition.

### 3.4. Communicate: Building Shared Knowledge

Communication enables locally acquired information to become collective knowledge. Without communication, individual observations remain isolated and coordinated intelligence cannot emerge[45].

Traditional swarm systems rely primarily on wireless communication through Wi-Fi, mesh networking, ad hoc networks, or cellular infrastructure. These technologies enable robots to exchange state estimates, maps, task assignments, and control information across distributed teams[46].

Communication may also occur through vision. Robots observe each other's positions, gestures, formations, or light signals to coordinate behavior without explicit data transmission. Biological systems further demonstrate stigmergic communication, where agents modify the environment through pheromone-like markers, construction, or environmental changes that subsequently influence collective decisions. Similar mechanisms have inspired robotic implementations using digital maps, virtual pheromones, and environmental annotations[47].

Because bandwidth remains limited, continuous communication is often unnecessary. Event-triggered communication transmits information only when significant environmental changes or decision thresholds occur, substantially reducing network load while maintaining collective performance[48].

More recently, semantic communication has emerged as an important paradigm for intelligent swarms. Rather than transmitting complete observations, robots communicate task-relevant semantic representations, latent features, or compressed world models. Such representations prioritize meaning over raw data, improving robustness under bandwidth constraints while supporting AI-driven decision making[19].

Communication therefore functions as the distributed nervous system that transforms isolated perception into collective awareness.

### 3.5. Coordinate: Collective Decision Making

Once information becomes shared, the swarm must transform knowledge into coherent decisions. Coordination represents the collective reasoning process through which distributed information is converted into organized behavior.

Consensus algorithms enable robots to agree on shared variables despite noisy observations and decentralized communication. Formation control maintains geometric relationships during navigation, surveillance, or transportation. Task allocation assigns robots to objectives according to capabilities, workload, spatial location, or resource constraints, while synchronization ensures temporally coordinated execution across multiple agents[49,50].

Resource sharing further extends coordination beyond task assignment. Robots increasingly exchange computational resources, sensing responsibilities, communication relays, and energy reserves to maximize collective efficiency. Such collaborative optimization reflects a transition from independent autonomy toward cooperative intelligence[51].

Coordination thus serves as the cognitive mechanism that converts distributed knowledge into collective intent.

### 3.6. Act: Distributed Execution in the Physical World

Collective decisions acquire meaning only through physical execution. Action represents the observable manifestation of swarm cognition.

Robot swarms perform distributed exploration by simultaneously covering large environments while minimizing redundancy and maintaining connectivity. Cooperative construction enables decentralized assembly of structures inspired by termites and ants. Collective manipulation allows multiple robots to transport objects exceeding the capabilities of individual agents, whereas coordinated transportation supports logistics, disaster response, and warehouse automation[8,9,52].

Importantly, distributed execution continuously generates new sensory information. Every movement modifies viewpoints, communication topology, environmental structure, and task progress. Consequently, action is not the endpoint of cognition but rather the beginning of the next cognitive cycle.

### 3.7. Learn: Learning from Collective Experience

Repeated interaction with the environment generates experience from which the swarm continuously improves. Reinforcement learning enables robots to optimize behaviors through trial-and-error interactions, while multi-agent reinforcement learning (MARL) extends these principles to decentralized teams operating under shared objectives[53]. Recent algorithms address challenges including non-stationarity, partial observability, and credit assignment, enabling increasingly scalable cooperative learning[27].

Federated learning allows robots to collaboratively train models without exchanging raw data, preserving bandwidth and privacy while exploiting distributed experience[54]. Graph neural networks further provide natural representations of dynamically changing communication topologies, enabling relational reasoning across robot teams[55].

Large foundation models introduce an additional paradigm shift. Vision-language models and multimodal foundation models provide powerful prior knowledge that supports semantic understanding, commonsense reasoning, and instruction following. Rather than learning entirely from scratch, future swarms may adapt pretrained world models through distributed interaction, dramatically reducing data requirements[30,56,57]. Learning therefore transforms accumulated experience into improved collective competence.

### 3.8. Adapt: Closing the Distributed Cognition Loop

Learning alone is insufficient unless it enables behavioral change. Adaptation closes the distributed cognition loop by translating accumulated knowledge into persistent improvements in collective performance.

Biological swarms routinely demonstrate remarkable resilience through self-repair, reorganization, and redundancy. Inspired by these systems, robotic swarms increasingly incorporate fault detection, autonomous recovery, dynamic task redistribution, and communication rerouting following robot failures[58].

Morphological adaptation represents another emerging capability. Modular robots can physically reconfigure to traverse difficult terrain, manipulate diverse objects, or recover from structural damage[59]. Soft robotic morphologies further enable continuous shape adaptation that improves environmental interaction[60].

Beyond individual missions, lifelong learning allows swarms to accumulate knowledge across deployments without catastrophic forgetting. As robots repeatedly interact with changing environments, their collective policies, communication protocols, and world models gradually evolve, increasing robustness under previously unseen conditions[61].

Adaptation ultimately feeds back into the environment. An improved swarm re-enters new missions with enhanced sensing strategies, communication policies, coordination mechanisms, and learned behaviors. Environmental interactions generate fresh experiences, initiating another iteration of the cognition cycle. Intelligence therefore emerges not as a static capability but as a continuous recursive process of environmental interaction, distributed information processing, collective action, and long-term adaptation.

This recursive cycle distinguishes distributed swarm cognition from traditional swarm intelligence. Whereas swarm intelligence primarily emphasizes decentralized behavioral rules, distributed swarm cognition emphasizes the continual generation, transformation, integration, and refinement of collective knowledge across the entire swarm.

## 4. Robot Embodiment and Environmental Influences

The collective intelligence of a swarm cannot be understood independently of the physical agents that instantiate it. Every sensing modality, locomotion mechanism, communication channel, and energy source imposes constraints on how information is acquired, propagated, transformed, and ultimately expressed as coordinated behavior. Unlike cloud-based distributed computing systems, robotic swarms exist within the physical world, where cognition emerges from continuous interactions among bodies, environments, and neighboring agents. Consequently, embodiment is not merely the platform on which swarm cognition operates. It fundamentally determines what the swarm can perceive, infer, communicate, and accomplish.

This perspective extends the principles of embodied cognition from individual robots to distributed collectives. Rather than viewing intelligence as residing solely within onboard processors or learning algorithms, swarm cognition emerges through the coupling between morphology, sensors, actuators, communication networks, and environmental dynamics. Physical design therefore becomes an integral component of distributed information processing. Different robotic embodiments naturally give rise to distinct cognitive capabilities, operating regimes, and limitations. **Figure 4** summarizes how morphology shapes the cognitive loop.

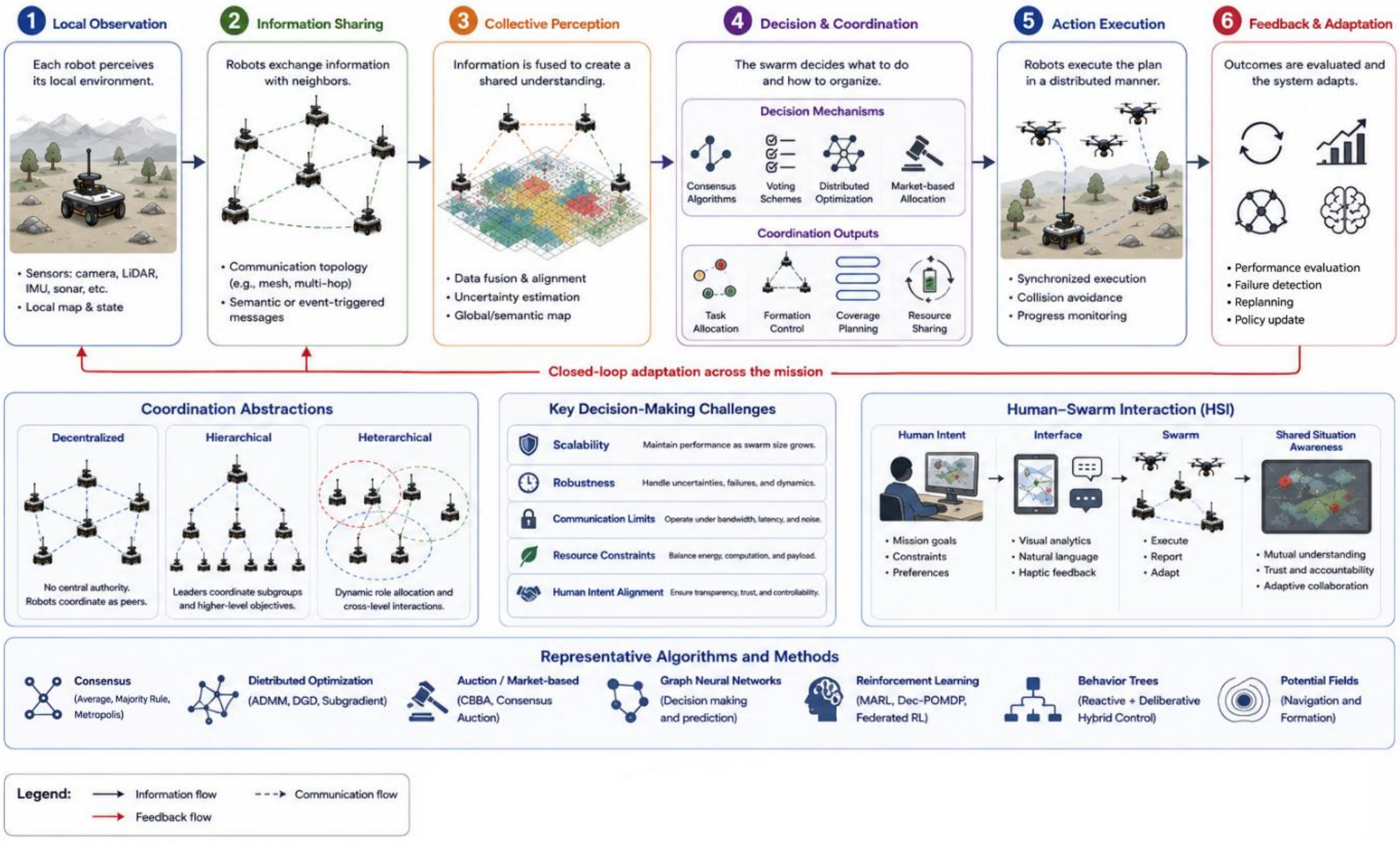

**Figure 4.** Embodiment Shapes Collective Cognition. Robot morphology, mobility, sensing, communication, computation, and energy constraints fundamentally influence how individual robots perceive, interact, and act. The complementary capabilities of diverse embodiments

enable robust, adaptive, and scalable collective cognition across different missions and environments

## 4.1. Environmental and Physical Boundary Conditions

The environment and robot embodiment jointly determine what information a swarm can acquire and exchange, and what actions it can perform. Environmental structure, observability, terrain or fluid dynamics, illumination, weather, obstacles, and resource distribution affect signal availability, sensing reliability, communication, and mobility. Robot embodiment determines which signals can be sensed, how information can be processed, and which physical responses are feasible.

These conditions are closely coupled. Motion changes sensing viewpoints and communication topology, while physical interaction modifies the environment. Such modifications can also preserve information that other robots subsequently use through stigmergy. The same coordination algorithm may therefore produce different collective outcomes when sensing range, communication medium, morphology, or environmental dynamics change.

Environment and embodiment should therefore be examined through their effects on sensing, communication, computation, energy use, action feasibility, and feedback. The following sections explore these effects across different robot types and then examine energy constraints and morphological computation as factors shared across embodiments.

## 4.2. Ground Robot Swarms

Ground robots represent the most extensively studied embodiment in swarm robotics because they provide stable locomotion, relatively large payload capacity, and reliable onboard sensing. Platforms such as Kilobot, e-puck, Khepera, and TurtleBot have served as canonical experimental systems for investigating collective exploration, foraging, mapping, object transport, and distributed decision making[8,32,62,63].

Differential-drive robots represent one common class of ground swarm robots. A representative model combines nonholonomic kinematics with simplified dynamics:

$$\left\{\begin{array}{c} \dot{\boldsymbol{q}}_i = S(\theta_i)\boldsymbol{\nu}_i \\ \boldsymbol{M}_i\dot{\boldsymbol{\nu}}_i + \boldsymbol{f}_i(\boldsymbol{\nu}_i) = \boldsymbol{\tau}_i + \boldsymbol{d}_i \end{array}\right. \tag{1}$$

The velocity vector, kinematic mapping, and inertia matrix are

$$\boldsymbol{\nu}_i = \begin{bmatrix} v_{\mathrm{i}} \\ \omega_{\mathrm{i}} \end{bmatrix}, \quad S(\theta_{\mathrm{i}}) = \begin{bmatrix} cos\ \theta_{\mathrm{i}} & 0 \\ sin\ \theta_{\mathrm{i}} & 0 \\ 0 & 1 \end{bmatrix}, \quad \boldsymbol{M}_i = \begin{bmatrix} m_{\mathrm{i}} & 0 \\ 0 & J_{\mathrm{i}} \end{bmatrix}$$

Where $\boldsymbol{q}_i = [x_i, y_i, \theta_i]^{\mathrm{T}}$ denotes planar pose and $\boldsymbol{\nu}_i = [v_i, \omega_i]^{\mathrm{T}}$ contains forward and angular velocities. The matrix $\boldsymbol{M}_i$ represents mass and yaw inertia, while $\boldsymbol{f}_i$, $\boldsymbol{\tau}_i$, and $\boldsymbol{d}_i$ denote resistance, control inputs, and external disturbances, respectively. The model assumes motion on a flat, horizontal surface, pure rolling without slip, a planar center of mass at the drive-axle midpoint, and negligible wheel-spin and motor-rotor inertia. Motion constraints and inertial effects limit collective execution, while changes in pose alter sensing viewpoints and communication connectivity[64].

Ground mobility enables prolonged interaction with the environment, allowing robots to exploit rich multimodal sensing, including cameras, LiDAR, tactile sensors, inertial measurement units, wheel odometry, and proximity sensors. Because localization uncertainty accumulates relatively slowly compared with aerial systems, ground swarms can construct accurate collective maps through distributed simultaneous localization and mapping (SLAM), collaborative frontier exploration, and decentralized occupancy grid fusion[34,65,66].

Importantly, physical interaction with the environment enables forms of cognition unavailable to purely virtual agents. Robots can manipulate objects, modify terrain, deposit physical markers, and exploit environmental memory through stigmergic interactions. Similar to social insects, information becomes embedded within the environment itself, reducing communication overhead while increasing collective robustness. Construction tasks performed by TERMES robots and collective transport demonstrated by multiple robotic platforms illustrate how physical interaction transforms the environment into an external distributed memory system[9,47,67].

Nevertheless, ground robots remain constrained by terrain accessibility, mobility speed, and obstacle negotiation. Uneven surfaces, stairs, mud, and debris can partition communication networks and fragment collective decision making. Consequently, cognition in terrestrial swarms often emphasizes robustness, redundancy, and local adaptation rather than rapid global coordination.

## 4.3. Aerial Robot Swarms

Aerial robot swarms introduce an entirely different cognitive regime. Unmanned aerial vehicles (UAVs) possess superior mobility, three-dimensional manoeuvrability, and large sensing coverage, enabling rapid exploration of dynamic environments that are inaccessible to ground systems[1].

Quadrotors represent one common class of aerial swarm robots. A representative rigid-body model combines translational and rotational motion:

$$
\begin{cases}
\dot{\boldsymbol{p}}_i = \boldsymbol{v}_i, \\
m_i \dot{\boldsymbol{v}}_i = m_i g \boldsymbol{e}_3 - T_i \boldsymbol{R}_i \boldsymbol{e}_3 + \boldsymbol{d}_{p,i}, \\
\dot{\boldsymbol{R}}_i = \boldsymbol{R}_i \widehat{\boldsymbol{\Omega}}_i, \\
\boldsymbol{J}_i \dot{\boldsymbol{\Omega}}_i + \boldsymbol{\Omega}_i \times (\boldsymbol{J}_i \boldsymbol{\Omega}_i) = \boldsymbol{\tau}_i + \boldsymbol{d}_{\Omega,i}.
\end{cases} \tag{2}
$$

Here, $\boldsymbol{p}_i$ and $\boldsymbol{v}_i$ denote the center-of-mass position and velocity in the inertial frame, and $\boldsymbol{R}_i \in SO(3)$ maps body-frame vectors to the inertial frame. The vector $\boldsymbol{\Omega}_i$ is the body-frame angular velocity, while $m_i$ and $\boldsymbol{J}_i$ are mass and body-frame inertia about the center of mass. The inputs $T_i \geq 0$ and $\boldsymbol{\tau}_i$ are total thrust and body-frame control torque. The disturbance force $\boldsymbol{d}_{p,i}$ and disturbance torque $\boldsymbol{d}_{\Omega,i}$ are expressed in the inertial and body frames, respectively. With $\boldsymbol{e}_3 = [0, 0, 1]^T$, the inertial third axis points downward and thrust acts along the negative body third axis. $g$ denotes gravitational acceleration[68].

The model neglects rotor dynamics and treats unmodeled aerodynamic effects as disturbances. Translational motion depends on attitude, constraining collective maneuvering, while changes in position and orientation alter sensing coverage and communication connectivity.

The elevated viewpoint of aerial robots substantially changes collective perception. Individual drones simultaneously observe large regions, allowing distributed multi-view sensing, cooperative surveillance, target tracking, precision agriculture, disaster assessment, and environmental monitoring[69–71]. Information acquired from multiple viewpoints can be fused into highly detailed three-dimensional reconstructions using decentralized mapping algorithms and distributed visual SLAM.

Unlike ground robots, aerial platforms continuously balance navigation, collision avoidance, communication maintenance, and energy management under strict flight dynamics. Consequently, swarm cognition becomes highly time dependent. Decisions must often be completed within seconds because delayed consensus may cause communication topology changes or battery depletion.

Communication also becomes more dynamic. Rapid motion continuously modifies wireless connectivity, producing intermittent links, changing network graphs, and temporary information bottlenecks. Distributed consensus algorithms must therefore tolerate asynchronous updates, packet loss, and topology switching[50].

The principal limitation of aerial cognition is energy. Flight consumes orders of magnitude more power than terrestrial locomotion, restricting sensing duration, computational complexity, and mission endurance. This limitation motivates energy-aware planning, adaptive communication scheduling, edge artificial intelligence, and collaborative workload distribution in which computational tasks migrate among neighboring drones according to remaining battery reserves[72,73].

## 4.4. Marine Surface Robot Swarms

Autonomous surface robots (ASRs) occupy a unique position between terrestrial and aerial robots. They benefit from relatively low locomotion energy requirements while operating across vast, highly dynamic environments characterized by waves, currents, tides, and changing weather[74].

Autonomous surface vehicles represent one common embodiment of marine robot swarms. Their horizontal motion can be described by a representative three-degree-of-freedom maneuvering model:

$$
\begin{cases}
\dot{\boldsymbol{\eta}}_i = \boldsymbol{R}(\psi_i)\boldsymbol{\nu}_i, \\
\boldsymbol{M}_i\dot{\boldsymbol{\nu}}_i + \boldsymbol{C}_i(\boldsymbol{\nu}_i)\boldsymbol{\nu}_i + \boldsymbol{D}_i(\boldsymbol{\nu}_i)\boldsymbol{\nu}_i = \boldsymbol{\tau}_i + \boldsymbol{d}_i
\end{cases} \tag{3}
$$

The planar coordinate transformation is:

$$
\boldsymbol{R}(\psi_i) = \begin{bmatrix}
\cos\psi_i & -\sin\psi_i & 0 \\
\sin\psi_i & \cos\psi_i & 0 \\
0 & 0 & 1
\end{bmatrix}
$$

Here, $\boldsymbol{\eta}_\mathrm{i} = [x_\mathrm{i}, y_\mathrm{i}, \psi_\mathrm{i}]^\mathrm{T}$ contains horizontal position and heading in the local North–East–Down frame, and $\boldsymbol{\nu}_\mathrm{i} = [u_\mathrm{i}, v_\mathrm{i}, r_\mathrm{i}]^\mathrm{T}$ contains body-frame surge and sway velocities and yaw rate. $\boldsymbol{M}_\mathrm{i}$ includes rigid-body and added-mass inertia; $\boldsymbol{C}_\mathrm{i}$ represents Coriolis and centripetal effects; and $\boldsymbol{D}_\mathrm{i}$ represents hydrodynamic damping. The vectors $\boldsymbol{\tau}_\mathrm{i}$ and $\boldsymbol{d}_\mathrm{i}$ contain body-frame control forces and yaw moment, and lumped disturbance forces and moment, respectively[75].

Marine robot swarms support applications including environmental monitoring, oceanographic sampling, pollution tracking, maritime surveillance, search and rescue, and autonomous shipping. Because environmental processes frequently evolve over spatial scales of kilometers, cognition relies heavily on distributed sensing over large geographic regions[76].

Water currents naturally transport information in both physical and statistical forms. Pollutant concentration gradients, temperature distributions, salinity fields, and biological indicators evolve continuously. Marine swarms therefore perform collective inference by integrating spatially distributed measurements collected over extended periods. This resembles a distributed sensor network with autonomous mobility.

Navigation uncertainty caused by wind, currents, and wave disturbances requires continual adaptation. Rather than pursuing perfectly accurate trajectories, marine swarms frequently optimize information gain, spatial coverage, and sampling efficiency while accounting for environmental uncertainty[77].

## 4.5. Underwater Robot Swarms

Underwater robot swarms represent one of the most challenging embodiments for distributed cognition. Radio frequency communication is largely unavailable underwater, requiring acoustic communication that suffers from extremely low bandwidth, long propagation delays, intermittent connectivity, and significant packet loss[78].

These communication limitations fundamentally reshape collective cognition. Robots cannot continuously synchronize global maps or exchange high-dimensional sensory information. Instead, underwater swarms rely on highly decentralized decision making, compressed information exchange, delayed consensus, and opportunistic communication whenever neighboring robots establish temporary acoustic links[79].

Autonomous underwater vehicles represent one common class of underwater robot swarm. A representative six-degree-of-freedom model combines kinematics and hydrodynamics:

$$
\begin{cases}
\dot{\boldsymbol{\eta}}_i = \boldsymbol{J}(\boldsymbol{\eta}_i)\boldsymbol{\nu}_i \\
\boldsymbol{M}_i\dot{\boldsymbol{\nu}}_i + \boldsymbol{C}_i(\boldsymbol{\nu}_i)\boldsymbol{\nu}_i + \boldsymbol{D}_i(\boldsymbol{\nu}_i)\boldsymbol{\nu}_i + \boldsymbol{g}_i(\boldsymbol{\eta}_i) = \boldsymbol{\tau}_i + \boldsymbol{d}_i
\end{cases} \tag{4}
$$

Here, $\boldsymbol{\eta}_\mathrm{i} = [x_\mathrm{i}, y_\mathrm{i}, z_\mathrm{i}, \varphi_\mathrm{i}, \theta_\mathrm{i}, \psi_\mathrm{i}]^\mathrm{T}$ contains position in the local North–East–Down frame and roll, pitch, and yaw angles. $\boldsymbol{\nu}_\mathrm{i} = [u_\mathrm{i}, v_\mathrm{i}, w_\mathrm{i}, p_\mathrm{i}, q_\mathrm{i}, r_\mathrm{i}]^\mathrm{T}$ contains body-frame linear and angular velocities. $\boldsymbol{J}(\boldsymbol{\eta}_\mathrm{i})$ maps these velocities to position and Euler-angle rates. The matrices $\boldsymbol{M}_\mathrm{i}$, $\boldsymbol{C}_\mathrm{i}$, and $\boldsymbol{D}_\mathrm{i}$ represent rigid-body and added-mass inertia, Coriolis and centripetal effects, and hydrodynamic damping, respectively. $\boldsymbol{g}_\mathrm{i}(\boldsymbol{\eta}_\mathrm{i})$ contains gravity and buoyancy restoring forces and moments, while $\boldsymbol{\tau}_\mathrm{i}$ and $\boldsymbol{d}_\mathrm{i}$ are body-frame control and lumped disturbance forces and moments. Hydrodynamic loads and limited actuation constrain collective motion, affecting observation positions and the geometry of acoustic communication links[75].

Perception is likewise constrained. Optical visibility may be severely degraded, GPS signals are unavailable, and localization often depends on inertial navigation, Doppler velocity logs, acoustic ranging, or simultaneous localization using sparse environmental landmarks[80].

Consequently, underwater cognition emphasizes local autonomy. Individual robots perform substantial onboard reasoning before selectively transmitting only high-value information. Event-triggered communication, probabilistic belief sharing, and distributed Bayesian estimation become essential components of collective intelligence in communication-constrained environments[81].

Despite these challenges, underwater swarms offer significant opportunities for large-scale ocean exploration, infrastructure inspection, marine ecosystem monitoring, and offshore energy maintenance, particularly when supported by autonomous surface vehicles acting as communication gateways.

## 4.6. Soft Robot Swarms

Soft robotics introduces an alternative embodiment in which compliant materials replace rigid mechanical structures. Deformable bodies fundamentally alter how robots interact with their environment, enabling safe contact, adaptive grasping, morphological adaptation, and passive mechanical intelligence[38,60].

Compliance effectively redistributes computation between control algorithms and body mechanics. Rather than explicitly calculating every contact force, soft materials naturally conform to surrounding objects, simplifying manipulation and locomotion. This phenomenon, often described as morphological computation or physical intelligence, demonstrates that cognition can emerge partially through body mechanics rather than digital computation alone[23].

At the swarm level, compliant robots exhibit collective behaviors unavailable to rigid systems. Large populations can squeeze through confined spaces, self-organize into deformable structures, collectively manipulate fragile objects, or distribute forces across many compliant contacts[82].

Recent advances in soft pneumatic actuators, dielectric elastomers, fluidic logic circuits, and programmable materials further suggest that future soft swarms may incorporate distributed sensing, distributed computation, and distributed actuation directly within their physical structures[83–85]. Such systems blur the traditional distinction between hardware and intelligence because mechanical behavior itself participates in distributed information processing.

## 4.7. Microrobot Swarms

Microrobotic swarms extend embodiment to microscopic length scales where physical laws differ dramatically from those governing conventional robots. At low Reynolds numbers, viscous forces dominate inertia, Brownian motion becomes significant, and locomotion mechanisms resemble those employed by microorganisms[86].

Magnetically actuated, chemically propelled, acoustically driven, and light-responsive microrobots have demonstrated collective transport, targeted drug delivery, minimally invasive surgery, and microscale assembly[87–89].

The severe limitations imposed by miniaturization dramatically constrain onboard sensing, communication, energy storage, and computation. Consequently, swarm cognition shifts from sophisticated individual reasoning toward emergent collective behavior. External magnetic fields, chemical gradients, and hydrodynamic interactions frequently replace explicit communication networks.

Instead of exchanging digital messages, microrobots often coordinate implicitly through shared environmental fields. Information processing therefore becomes highly distributed across physical interactions among robots, fluids, and external control systems. This represents one of the clearest demonstrations that cognition can emerge without complex onboard intelligence.

## 4.8. Heterogeneous Swarms

Biological collectives rarely consist of identical individuals. Ant colonies contain specialized workers, soldiers, and queens. Human organizations similarly depend upon heterogeneous expertise. Robotic swarms increasingly adopt comparable principles by integrating multiple robot types with complementary sensing, mobility, and manipulation capabilities[90].

Heterogeneous swarms combine ground robots, aerial drones, underwater vehicles, manipulators, and stationary sensor nodes into integrated cognitive ecosystems. Each platform contributes distinct perceptual and operational capabilities while compensating for the limitations of others.

For example, aerial drones rapidly identify targets and generate global maps, ground robots perform manipulation and transportation, underwater vehicles inspect submerged infrastructure, and stationary sensors provide continuous environmental monitoring. Distributed cognition emerges through information fusion across heterogeneous embodiments rather than homogeneous replication[91].

This diversity substantially increases resilience because failure of one platform does not eliminate an entire sensing modality or mobility capability. However, heterogeneity also introduces challenges in communication interoperability, semantic information representation, task allocation, and distributed reasoning across robots with vastly different computational resources.

## 4.9. Energy as a Cognitive Constraint

Energy is frequently treated as a resource management problem, yet it also represents a fundamental cognitive constraint. Every sensing operation, communication event, computational process, and physical action consumes energy. Consequently, the cognitive capacity of a swarm is directly bounded by its available energy budget.

Energy-aware swarm cognition therefore extends beyond battery management. Robots must determine when to sense, when to communicate, which information to transmit, which tasks to execute, and when to remain inactive. Adaptive duty cycling, event-triggered communication, decentralized scheduling, and collaborative computation emerge as cognitive strategies that maximize collective information gain per unit energy[92].

Recent developments in wireless charging, autonomous docking, renewable energy harvesting, and mobile charging robots further transform energy from a static constraint into a dynamic component of collective decision making[93]. Future swarms may actively redistribute energy resources through cooperative charging and autonomous infrastructure management.

## 4.10. Physical Intelligence and Morphological Computation

The concept of physical intelligence provides a unifying framework linking embodiment and cognition. Physical intelligence recognizes that intelligent behavior arises not only from software algorithms but also from carefully designed interactions among morphology, materials, mechanics, and environmental physics[94].

Morphological computation reduces computational burden by exploiting compliant structures, passive dynamics, self-stabilizing mechanisms, and material properties. Walking robots benefit from passive dynamic locomotion, compliant grippers conform naturally to object geometry, and flexible wings exploit aerodynamic interactions without explicit optimization[95].

Within robotic swarms, physical intelligence extends beyond individual robots. Collective morphology, environmental modification, and distributed mechanical interactions all contribute to emergent cognition. Swarm bridges formed by ants, self-assembling robotic structures, collective transport, and distributed construction illustrate how intelligence emerges through coordinated physical organization rather than centralized computation[96].

As swarm robotics increasingly incorporates adaptive materials, programmable matter, biohybrid systems, and embodied artificial intelligence, the boundary between computation and mechanics will continue to diminish. Future distributed cognitive systems are therefore likely to integrate learning algorithms, physical intelligence, and environmental interactions into a unified computational substrate in which embodiment is not merely an implementation detail but an essential component of cognition itself.

# 5. Sense and Communicate: From Local Observations to Collective Perception

Within the cognition loop, sensing generates local and incomplete observations, whereas communication determines which observations, beliefs, uncertainties, or semantic abstractions become available beyond the originating robot. Collective perception emerges only after these distributed information fragments are selected, exchanged, aligned, and fused[97,98].

Communication represents the information backbone of swarm cognition. While embodiment determines how individual robots interact with the physical world, communication determines how local observations become collective knowledge. Unlike centralized robotic systems, no single robot possesses a complete understanding of the environment. Instead, global perception emerges through the continuous exchange, fusion, filtering, and interpretation of distributed observations[99]. Consequently, communication should not be viewed merely as a networking problem. It is a cognitive process that transforms fragmented local experiences into coherent collective intelligence.

Traditional swarm robotics has largely emphasized reliable message passing, connectivity maintenance, and bandwidth optimization[46]. However, future robot swarms will increasingly rely on communication to support distributed reasoning, uncertainty estimation, semantic understanding, and collaborative decision making. Rather than transmitting raw sensor measurements, robots will exchange meaningful abstractions, confidence estimates, task intentions, environmental hypotheses, and learned representations[19,100,101]. In this perspective, communication evolves from packet delivery into distributed cognition.

Communication connects distributed sensing with collective coordination in the proposed Distributed Swarm Cognition framework. Information acquired through distributed sensing is selectively communicated, integrated with observations from neighboring robots, and transformed into a shared situational awareness that guides collective behaviour [49,99](Figure 3).

## 5.1. Distributed Sensing

One of the defining strengths of robot swarms is their ability to distribute sensing across space and time. Instead of relying on a single sensor platform with a fixed viewpoint, dozens or hundreds of robots simultaneously observe different regions of the environment. This spatial diversity substantially improves coverage, robustness, and resilience against occlusions or sensor failures.

Distributed sensing is inspired by biological collectives. Ant colonies detect food sources through numerous local encounters, honeybees estimate environmental quality using independent scouts, and fish schools monitor predators through many partially overlapping visual fields. None of these organisms possesses complete environmental information individually, yet together they generate highly accurate collective perception[3,5].

Robot swarms exploit similar principles across numerous applications. During environmental monitoring, multiple aerial robots simultaneously measure atmospheric variables such as temperature, humidity, wind velocity, and gas concentrations to generate high-resolution spatial maps[2]. Ground robot swarms monitor radiation, chemical contamination, and agricultural conditions over large geographic regions[102]. Marine and underwater robot swarms collaboratively observe coral reefs, ocean currents, and marine biodiversity where communication infrastructure is unavailable[103].

Distributed sensing provides several important advantages. First, spatial redundancy increases robustness against sensor noise. Independent observations can be statistically combined to reject erroneous measurements. Second, multi-view sensing overcomes occlusion. Objects hidden from one robot may remain visible from another viewing angle. Third, temporal persistence enables long-duration monitoring as robots revisit locations over time. Finally, sensing scales naturally with swarm size because additional robots increase observational capacity without centralized infrastructure.

However, distributed sensing also introduces several challenges. Individual robots possess heterogeneous sensing capabilities, operate under different environmental conditions, and collect observations asynchronously. Sensor measurements often exhibit varying uncertainty, latency, and reliability. Consequently, distributed sensing alone is insufficient. Effective collective perception requires mechanisms that integrate these fragmented observations into coherent environmental representations.

## 5.2. Collective Sensor Fusion

Sensor fusion combines heterogeneous observations into a unified estimate of environmental state. In centralized robotic systems, fusion typically occurs within a single processor. Swarm systems instead perform distributed sensor fusion, where each robot contributes partial information while maintaining only local communication.

Distributed fusion methods include Bayesian estimation, Kalman filtering, information filters, covariance intersection, distributed particle filters, factor graph optimization, and belief propagation[97,98,104,105]. Rather than transmitting complete sensor datasets, robots exchange probabilistic beliefs or compressed state estimates, allowing the swarm to approximate global knowledge with limited communication overhead.

Recent advances increasingly employ graph-based representations. Robots form dynamic communication graphs in which vertices represent agents and edges represent communication links. Information propagates throughout these graphs via consensus algorithms, graph neural networks (GNNs), and distributed optimization methods[55,106]. These approaches naturally accommodate changing communication topology and partial connectivity while exploiting relational structures among neighboring robots.

Multimodal sensor fusion enhances collective perception by combining complementary measurements across heterogeneous robots. These measurements may include visual and thermal imagery, LiDAR and radar returns, hyperspectral data, acoustic signals, inertial measurements, GPS positioning, and force and tactile feedback. Their integration can reduce sensing ambiguity and improve the reliability of swarm perception under varying environmental conditions.

Each sensing modality exhibits distinct strengths and limitations. Vision provides semantic richness but suffers under poor illumination. LiDAR offers geometric precision but limited semantic interpretation. Thermal imaging detects living organisms under darkness but lacks structural information. Acoustic sensing enables underwater operation where optical sensing becomes ineffective.

Distributed fusion combines complementary sensing modalities, reducing ambiguity while improving environmental understanding.

Recent work has also explored learned feature fusion using deep neural networks. Instead of manually engineered measurement models, robots exchange latent feature representations generated by convolutional or transformer architectures[99]. Learned representations often require significantly lower bandwidth while preserving task-relevant information.

Importantly, uncertainty estimation remains central to distributed fusion. Confidence-aware fusion prevents unreliable observations from dominating collective estimates, particularly under adverse environmental conditions.

## 5.3. Collective Localization and Shared Mapping

Localization provides the spatial reference upon which collective cognition depends. Without consistent localization, observations from different robots cannot be accurately integrated.

Traditional localization methods rely on GPS, which performs well outdoors but deteriorates in urban canyons, forests, indoor environments, underground mines, and underwater settings. Robot swarms therefore increasingly employ collaborative localization techniques.

Collaborative localization enables robots to estimate their own positions using observations from neighboring agents. Relative ranging, inter-robot vision, ultra-wideband (UWB), LiDAR overlap, visual landmarks, and mutual observations collectively reduce localization uncertainty[107,108].

Distributed simultaneous localization and mapping (SLAM) extends these principles further. Multiple robots jointly construct maps while simultaneously estimating their own trajectories[13]. Rather than building isolated maps, robots continuously merge local observations into a common world representation.

Distributed SLAM combines observations from multiple robots to accelerate exploration and improve map completeness. Shared observations and inter-robot loop closures can reduce localization drift, while distributed mapping can support continued operation after individual robot failures and extend coverage to larger environments.

Recent systems employ pose graph optimization distributed across multiple robots rather than relying on centralized computation[43]. Loop closures discovered by one robot immediately benefit localization estimates throughout the swarm.

Emerging semantic SLAM methods incorporate object recognition into mapping. Instead of representing environments solely as geometric point clouds, robots identify semantically meaningful entities such as doors, vehicles, trees, victims, or infrastructure[109]. Semantic maps provide significantly richer information for downstream planning and decision making.

Collective localization therefore transforms navigation from an individual capability into a shared cognitive resource.

## 5.4. Communication Topology

Communication topology strongly influences how quickly information spreads throughout a swarm. Because robots possess limited communication range, information typically propagates through multi-hop networks whose structure continuously changes as robots move.

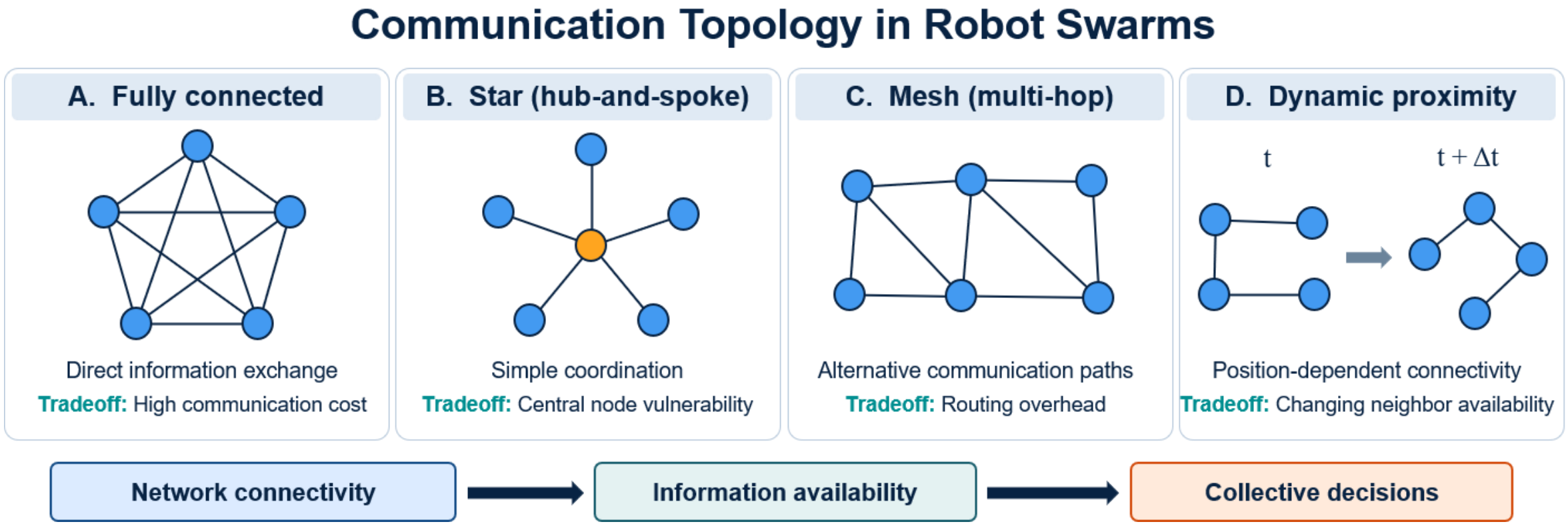

**Figure 5.** Common communication topologies in robot swarms. Fully connected, star, mesh, and dynamic proximity networks illustrate how connectivity shapes information exchange, communication cost, and resilience to failures, thereby influencing collective decision making

Communication topology determines how information is distributed across a swarm and influences coordination efficiency, communication cost, and resilience to failures. Fully connected networks support direct information exchange among all robots, but their communication demands increase rapidly with swarm size. Star topologies simplify coordination through a central node, whose failure may disrupt information exchange. Mesh networks provide alternative communication paths, improving resilience at the cost of additional routing overhead. In mobile swarms, connectivity changes with robot positions and local interactions and can be represented using proximity-based graphs, including geometric graphs, Delaunay triangulations, Gabriel graphs, and nearest-neighbor graphs[110]. These structures determine which observations are available to each robot and how effectively local information supports collective decisions.

Graph theory has therefore become a fundamental analytical tool for swarm communication. Connectivity, algebraic graph connectivity, network diameter, clustering coefficient, and spectral properties directly influence consensus convergence, resilience, and coordination performance[111].

Adaptive topology control has become an active area of research. Rather than maintaining fixed communication structures, robots dynamically adjust their communication links according to task requirements, environmental conditions, or energy availability. These adjustments may help maintain connectivity during exploration, reduce bandwidth demand under congestion, strengthen communication around high-priority tasks, and increase redundancy near hazardous regions.

Event-triggered communication further reduces unnecessary message transmission. Instead of continuously broadcasting information, robots communicate only when local state changes exceed predefined thresholds[112]. Such strategies substantially reduce communication load while preserving estimation accuracy.

Future swarm cognition will increasingly integrate topology optimization with planning, allowing robots to move not only for sensing or task execution but also to improve information flow throughout the collective.

## 5.5. Semantic Communication

Conventional communication systems prioritize accurate transmission of bits. However, cognitive systems primarily require accurate transmission of meaning.

Semantic communication represents an emerging paradigm in which robots exchange task-relevant information rather than raw sensor measurements[19,113]. Instead of transmitting complete images, robots may communicate concise messages such as “victim detected,” “obstacle moving east,” “bridge structurally damaged,” “battery critically low,” or “high-confidence gas leak.” This shift substantially reduces bandwidth requirements while preserving information that directly influences decision making.

Recent advances in artificial intelligence have accelerated semantic communication. Foundation vision-language models, multimodal transformers, and large language models enable robots to generate high-level scene descriptions, summarize observations, and communicate symbolic knowledge[30,114].

Semantic communication also supports heterogeneous robot teams. Aerial robots can describe regions requiring inspection, enabling ground robots to navigate directly toward relevant targets. Underwater robots may summarize seabed conditions for surface vehicles without transmitting large sonar datasets.

Knowledge graphs and scene graphs further organize semantic information into structured relational representations. Rather than exchanging isolated observations, robots communicate interconnected environmental concepts including objects, relationships, temporal events, and task progress.

An important challenge remains ensuring semantic consistency across heterogeneous robots. Shared ontologies, standardized representations, and continual learning will likely become essential components of future swarm cognition architectures.

Ultimately, semantic communication shifts swarm intelligence from exchanging data toward exchanging knowledge.

## 5.6. Stigmergy and Environmental Communication

Communication need not occur directly between robots. Biological swarms frequently coordinate through modifications to the environment, a mechanism known as stigmergy[115].

Classic examples include pheromone trails in ant colonies, nest construction in termites, and path marking in social insects. Individual agents indirectly communicate by altering shared environmental structures that influence subsequent behavior. Robot swarms increasingly exploit analogous mechanisms.

*Physical Stigmergy in Collective Construction*: Physical stigmergy also appears in collective construction tasks. Robots building structures modify the environment, creating new affordances that guide subsequent assembly actions without explicit communication[9].

*Digital Stigmergy and Persistent Memory*: Robot swarms increasingly exploit analogous mechanisms. Digital pheromone systems store virtual markers within maps, allowing robots to reinforce successful paths or indicate hazardous regions[116]. Environmental occupancy maps accumulate exploration history, enabling robots to avoid redundant coverage. Shared digital twin environments provide persistent memory that can survive individual robot failures.

*Cloud-Based Shared Memory*: Cloud robotics extends stigmergic communication through shared external memory. Robots continuously update common databases containing maps, object locations, task status, and learned experience. Newly arriving robots can access accumulated swarm knowledge. When these records guide subsequent actions, they support indirect coordination and reduce the need for repeated direct information exchange.

Importantly, stigmergy reduces communication complexity because information becomes embedded within the environment itself rather than repeatedly transmitted across communication channels. This mechanism provides remarkable scalability and robustness, particularly when direct communication becomes unreliable.

## 5.7. Communication-Aware Planning

Communication should no longer be treated as an afterthought during motion planning. Instead, future robot swarms will explicitly reason about communication quality while planning actions. Communication-aware planning jointly optimizes sensing, mobility, connectivity, and task execution[117]. Robots select trajectories that maximize both mission performance and information exchange. Examples include maintaining relay robots between disconnected exploration teams, positioning aerial vehicles as communication hubs, or dynamically adjusting formations to preserve network connectivity.

Communication-aware planning becomes particularly important in GPS-denied environments, underground tunnels, dense forests, disaster sites, underwater missions, and contested electromagnetic environments where communication quality varies dramatically.

Recent work increasingly models communication as part of the planning objective. Multi-objective optimization simultaneously considers travel distance, sensing quality, energy consumption, communication reliability, and localization uncertainty[90]. Reinforcement learning approaches similarly learn communication policies that balance information sharing against bandwidth and energy constraints[100].

The emergence of integrated sensing and communications (ISAC) technologies further blurs the distinction between perception and networking. Future wireless systems may simultaneously estimate environmental state while exchanging information, enabling robots to treat communication signals themselves as sensing modalities[118].

Within the Distributed Swarm Cognition framework, communication-aware planning closes the perception-action loop. Information exchange is no longer passive infrastructure but an active component of intelligent behavior. Robots move not only to accomplish physical objectives but also to optimize collective cognition itself.

Communication enables individual observations to become collective understanding. Distributed sensing provides complementary environmental information, distributed fusion integrates heterogeneous observations, collaborative localization establishes shared spatial awareness, semantic communication exchanges meaning rather than raw data, stigmergy embeds memory within the environment, and communication-aware planning actively optimizes information flow during task execution. Together, these mechanisms transform robot swarms from collections of independent sensing agents into distributed cognitive systems capable of maintaining coherent situational awareness despite limited communication, uncertainty, and dynamic environments.

Learned and semantic communication methods improve task efficiency in controlled studies, but evidence at swarm scale remains limited. Reported gains are frequently sensitive to simulator assumptions, synchronized training, stable topology, and idealized channels. Physical validation should therefore report bandwidth, latency, packet loss, energy cost, topology changes, and performance degradation relative to non-communicating and rule-based baselines.

## 6. Coordinate: Collective Decision Making and Task Organization

In the Distributed Swarm Cognition loop, coordination begins after task-relevant information has been distributed or fused. Its output is collective intent expressed through consensus variables, role assignments, task allocations, formations, plans, or resource schedules. Coordination should therefore be distinguished from physical execution: it specifies what the swarm intends to do, whereas the Act stage determines how that intent is realized in the environment.

Collective decision making represents the computational core of swarm cognition. If perception determines what a swarm knows about its environment and communication determines how information spreads, decision making determines how that information is transformed into coordinated action. Unlike centralized robotic systems, where a single controller optimizes global objectives using complete information, robot swarms operate under severe communication, sensing, and computational constraints. Individual robots possess only local observations, communicate intermittently, and frequently experience uncertainty arising from sensing noise, packet loss, and dynamic environments. Nevertheless, through distributed interactions they are capable of reaching coherent collective decisions that often approximate globally optimal solutions without centralized coordination[10,11,32,119].

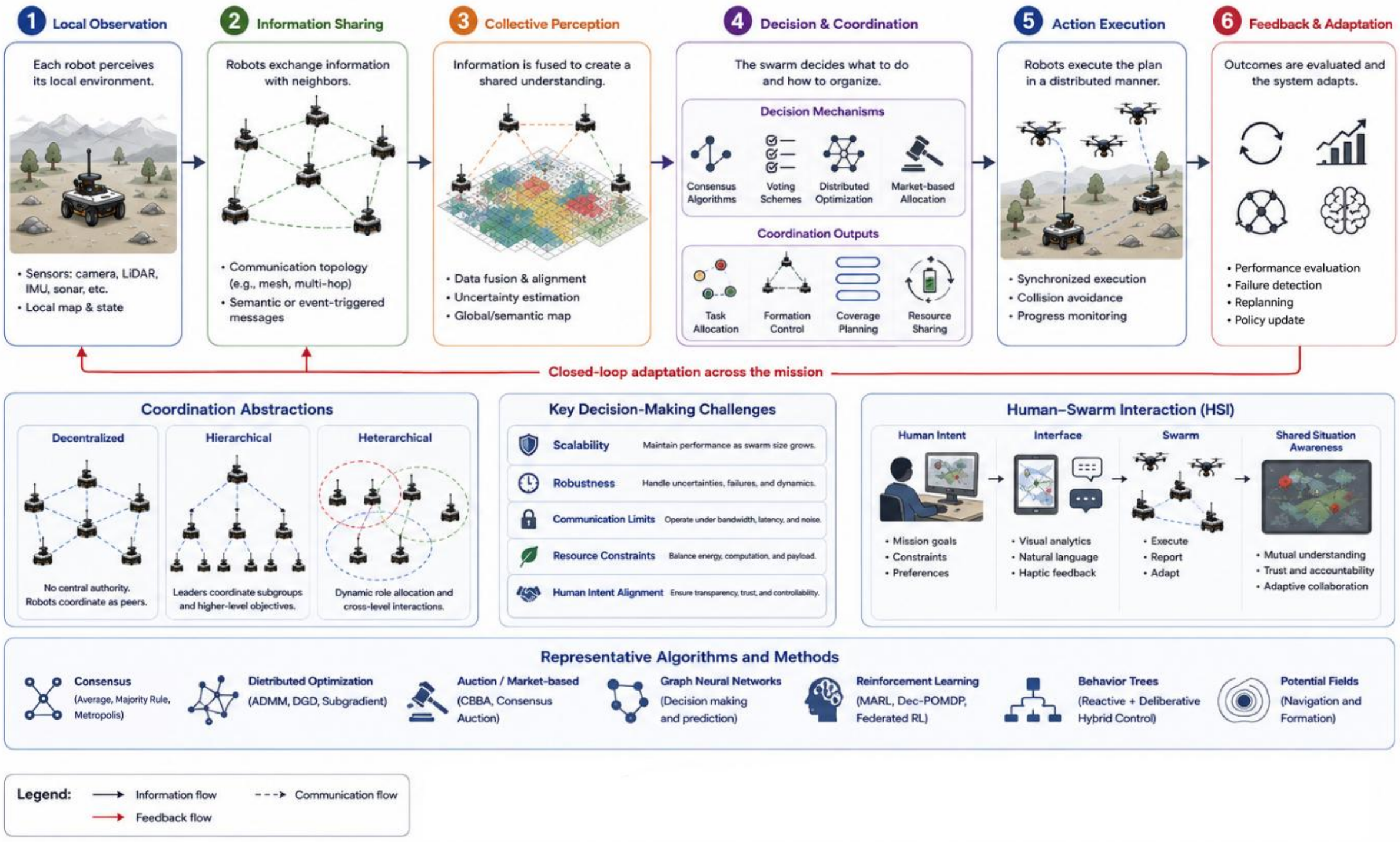

**Figure 6.** Collective Decision Making in Robot Swarms. Local observations are integrated through communication, collective perception, and distributed coordination to achieve consensus, task allocation, and synchronized actions. Continuous feedback enables adaptation, resilience, and robust mission execution in dynamic environments.

From the perspective of distributed swarm cognition, collective decision making constitutes the transition from shared knowledge to collective intent. Every decision emerges from continuous interactions among sensing, communication, learning, embodiment, and environmental feedback. Rather than solving isolated optimization problems, swarm cognition continuously evaluates alternative actions, updates beliefs, reallocates resources, and adapts coordination strategies throughout task execution. This section reviews the principal computational mechanisms underlying collective decision making, spanning consensus algorithms, voting mechanisms, distributed task allocation, formation control, coverage optimization, distributed optimization, behavior trees, hierarchical control architectures, and human supervisory control.

## 6.1. Consensus

Consensus algorithms enable geographically distributed robots to agree upon shared variables despite possessing only local information. Consensus forms the mathematical foundation for cooperative estimation, distributed localization, formation maintenance, synchronization, and collective planning[49,50].

Average consensus algorithms remain among the most extensively studied approaches. Each robot repeatedly exchanges state estimates with neighboring robots while updating its own estimate according to local interaction rules. Under appropriate graph connectivity conditions, all robots converge toward a common value without requiring centralized coordination. Consensus protocols exhibit remarkable scalability because communication complexity depends primarily on local neighborhood size rather than overall swarm size[49].

Consensus has expanded considerably beyond simple averaging. Modern swarm systems employ dynamic consensus algorithms capable of tracking time-varying quantities, event-triggered consensus that reduces communi cation burden, resilient consensus against adversarial robots, and finite-time consensus methods that accelerate convergence[48,120–122].

Graph theory provides the theoretical basis for consensus convergence. Algebraic connectivity, Laplacian eigenvalues, network topology, communication delays, and packet losses directly influence convergence speed and robustness. Sparse communication networks reduce bandwidth consumption but may slow convergence, whereas highly connected networks improve agreement at the expense of communication overhead[50].

Machine learning increasingly augments consensus algorithms. Graph neural networks (GNNs) have recently been used to learn adaptive consensus policies that outperform handcrafted update rules under dynamic network conditions while maintaining decentralized execution[123].

Within the swarm cognition framework, consensus represents collective belief formation. Rather than merely averaging numerical values, robots continuously integrate distributed observations into coherent shared representations that guide subsequent decision making.

## 6.2. Voting Mechanisms

Many swarm decisions involve selecting among discrete alternatives rather than estimating continuous variables. Examples include selecting exploration regions, choosing transportation routes, identifying construction locations, electing leader robots, or determining mission priorities. Voting mechanisms provide biologically inspired solutions for these decision problems[3,119].

Biological collectives demonstrate remarkably efficient voting strategies. Honeybee swarms select new nest locations through decentralized recruitment and inhibition mechanisms, while ant colonies collectively identify efficient foraging paths through pheromone reinforcement. These biological examples have inspired numerous robotic voting algorithms[119].

Majority voting remains the simplest implementation. Each robot independently evaluates candidate actions before broadcasting its preference. The alternative receiving the greatest number of votes becomes the collective decision. Although computationally efficient, majority voting may neglect uncertainty associated with individual observations.

Confidence-weighted voting addresses this limitation by assigning greater influence to robots possessing higher sensing confidence or superior information quality[124]. Bayesian voting methods further incorporate probabilistic uncertainty, enabling robots to continuously update belief distributions as additional evidence becomes available[125].

More sophisticated mechanisms employ quorum sensing, in which collective action is initiated only after sufficient agreement has emerged. Quorum thresholds naturally balance decision speed against decision accuracy. Low thresholds enable rapid adaptation but increase susceptibility to incorrect decisions, whereas high thresholds improve reliability while delaying action[126].

Recent work has explored adaptive voting strategies that modify quorum thresholds according to environmental uncertainty, communication reliability, and mission urgency. Reinforcement learning has further enabled swarms to optimize voting policies online according to task performance[127].

Voting therefore functions as a distributed evidence accumulation process that transforms diverse local observations into unified collective choices.

## 6.3. Distributed Task Allocation

Efficient task allocation determines how robots distribute limited resources across competing objectives. Applications include search and rescue, warehouse automation, environmental monitoring, infrastructure inspection, precision agriculture, and autonomous construction[14]. Traditional centralized assignment algorithms rapidly become computationally infeasible as swarm size increases. Distributed task allocation instead relies upon local interactions among neighboring robots.

Market-based methods remain particularly influential. Robots estimate the cost of performing individual tasks before submitting bids through distributed auction mechanisms. Tasks are assigned to robots minimizing estimated cost while preserving decentralized execution[128]. Contract Net Protocols extend auction mechanisms by allowing dynamic negotiation among robots as environmental conditions evolve. More recent algorithms employ combinatorial auctions that simultaneously allocate multiple interdependent tasks[129].

Swarm intelligence has also inspired biologically motivated allocation mechanisms. Response threshold models, derived from social insect colonies, assume that each robot possesses intrinsic activation thresholds for specific task types. Robots probabilistically switch between tasks according to local demand, naturally balancing workload without explicit communication[6]. Multi-agent reinforcement learning (MARL) has significantly advanced adaptive task allocation. Instead of relying upon handcrafted heuristics, robots learn cooperative allocation policies directly from experience. Recent methods combine MARL with graph neural networks and transformer architectures to improve scalability across large heterogeneous swarms[27,130,131].

Task allocation increasingly incorporates uncertainty-aware planning, heterogeneous robot capabilities, battery constraints, communication quality, and environmental dynamics, producing substantially more robust resource allocation than earlier static approaches. Within distributed swarm cognition, task allocation transforms collective intent into coordinated specialization, allowing individual robots to assume complementary roles while maximizing overall swarm performance.

## 6.4. Formation Control

Formation control enables multiple robots to maintain desired geometric relationships during coordinated motion. Stable formations improve sensing coverage, communication connectivity, obstacle avoidance, cooperative manipulation, and transportation efficiency[132].

Early formation control relied upon leader-follower architectures, where designated leaders generated trajectories that followers subsequently tracked. Although computationally simple, these approaches suffer from single-point failures when leaders become unavailable.

Behavior-based approaches eliminate dedicated leaders by allowing formations to emerge through local interaction rules. Distance maintenance, bearing control, collision avoidance, and neighbor alignment collectively produce globally coherent formations despite purely decentralized execution[133].

Virtual structure methods treat the swarm as a rigid geometric entity whose individual robots maintain assigned positions relative to a shared coordinate frame[132]. More recently, graph rigidity theory has provided rigorous guarantees regarding formation stability under distributed communication constraints[134].

Adaptive formation control now incorporates obstacle avoidance, communication quality, environmental uncertainty, heterogeneous dynamics, and energy efficiency. Deep reinforcement learning has further enabled swarms to discover novel formation strategies that outperform manually designed controllers in highly dynamic environments[135].

Formation control therefore represents a spatial manifestation of collective cognition, where distributed decisions continuously regulate geometric organization according to evolving mission requirements.

## 6.5. Coverage

Coverage planning seeks to maximize environmental observation while minimizing sensing redundancy and resource consumption. Coverage problems arise in environmental monitoring, disaster assessment, precision agriculture, surveillance, demining, and search operations[136].

Classical approaches partition environments using Voronoi tessellations, assigning responsibility regions to individual robots while minimizing overlap. Lloyd's algorithm remains a widely used solution for centroidal Voronoi optimization[137].

Potential field methods instead generate attractive forces toward unexplored regions while repulsive forces discourage redundant sensing and inter-robot collisions[138].

Dynamic environments require adaptive coverage algorithms capable of responding to moving targets, changing priorities, and uncertain sensing conditions. Information-theoretic approaches quantify uncertainty reduction using entropy metrics, directing robots toward regions providing maximal expected information gain[139].

Recent learning-based approaches combine reinforcement learning, graph neural networks, and probabilistic mapping to improve long-term exploration efficiency in partially observable environments[123].

Coverage planning exemplifies distributed decision making because no individual robot possesses complete environmental knowledge. Global coverage emerges from continuous local decisions regarding movement, sensing, and communication.

## 6.6. Distributed Optimization

Many swarm behaviors can be formulated as optimization problems involving competing objectives, including travel distance, energy consumption, communication cost, sensing quality, and task completion time. Centralized optimization rapidly becomes computationally intractable for large swarms, motivating distributed optimization algorithms[140].

Alternating Direction Method of Multipliers (ADMM) has become particularly influential because it decomposes global optimization problems into smaller local subproblems solved independently by individual robots before exchanging compact summary information[141].

Distributed gradient descent similarly allows robots to optimize shared objective functions through iterative local updates. Consensus optimization combines gradient methods with consensus algorithms to achieve convergence despite decentralized information[142].

Swarm intelligence metaheuristics remain widely employed for nonconvex optimization problems. Particle Swarm Optimization (PSO), Ant Colony Optimization (ACO), Artificial Bee Colony optimization, and Firefly Algorithms continue to inspire distributed robotic optimization despite originally being developed as computational algorithms[22].

Machine learning increasingly augments distributed optimization by learning adaptive optimization policies that balance computation, communication, and convergence speed according to environmental conditions[141].

Distributed optimization provides the computational machinery through which swarm cognition continuously refines collective decisions while respecting decentralized information constraints.

## 6.7. Behavior Trees

Behavior trees (BTs) have emerged as a modular and interpretable framework for coordinating complex robotic behaviors. Originally developed within computer gaming, BTs now provide hierarchical task execution architectures that improve robustness, reusability, and transparency compared with finite state machines[143].

Behavior trees organize robot behaviors into hierarchical execution nodes comprising selectors, sequences, decorators, and action nodes. Complex missions emerge through recursive combinations of these simple behavioral primitives.

Recent research extends BTs beyond individual robots toward distributed swarm behavior trees. Shared task nodes coordinate cooperative manipulation, synchronized exploration, distributed transport, and adaptive mission execution while preserving decentralized autonomy[143].

Behavior trees integrate naturally with planning algorithms, reinforcement learning, and symbolic reasoning. Learned action policies may populate leaf nodes while higher-level mission logic remains interpretable to human operators.

This modularity makes behavior trees particularly attractive for safety-critical applications where transparent decision logic remains essential.

## 6.8. Hierarchical Control

Although robot swarms emphasize decentralization, many real-world systems employ hierarchical control architectures that balance centralized planning with distributed execution[90].

Hierarchical control separates decision making across multiple temporal and spatial scales. High-level mission planners determine global objectives, intermediate coordination layers allocate resources, while individual robots execute local control policies using onboard sensing and computation.

Hybrid architectures substantially improve scalability because computationally intensive planning occurs infrequently while reactive behaviors remain fully decentralized.

Recent architectures integrate cloud robotics, edge computing, and onboard intelligence into multi-level decision hierarchies. Foundation models may provide semantic mission planning, whereas decentralized controllers perform low-latency local adaptation[15].

Hierarchical swarm cognition therefore combines strategic reasoning with distributed autonomy, allowing swarms to exploit global knowledge without sacrificing local robustness.

## 6.9. Human Supervision

Despite remarkable advances in autonomous decision making, human supervision remains indispensable for many high consequence applications including disaster response, defense, healthcare, infrastructure inspection, and space exploration[144].

Human-swarm interaction (HSI) investigates how a single operator can effectively supervise hundreds or even thousands of autonomous robots. Effective supervision requires intuitive visualization, explainable autonomy, adaptive workload management, and bidirectional communication[145].

Mixed-initiative control has emerged as a particularly promising paradigm. Rather than continuously controlling individual robots, humans specify mission objectives, constraints, or high-level guidance while autonomous swarm controllers determine low-level execution details[146].

Adjustable autonomy further enables control authority to shift dynamically between human operators and autonomous algorithms according to environmental uncertainty, operator workload, or mission complexity[147].

Recent advances in foundation models and multimodal large language models offer new opportunities for natural language interaction with robot swarms. Operators may specify complex missions using conversational instructions while explainable AI techniques provide transparent summaries of swarm reasoning and predicted outcomes[30].

Within the distributed swarm cognition framework, humans become an integral component of the cognitive loop rather than external supervisors. Human knowledge, strategic reasoning, ethical judgment, and contextual understanding complement distributed robotic intelligence, producing hybrid cognitive systems that leverage the strengths of both biological and artificial decision makers.

Collectively, these decision-making mechanisms complete the transition from distributed perception to coordinated action within the swarm cognition loop. Consensus establishes shared beliefs, voting selects alternatives, task allocation distributes responsibilities, formation and coverage organize physical behavior, distributed optimization refines collective performance, behavior trees structure execution, hierarchical architectures integrate planning across multiple scales, and human supervision provides strategic oversight. Together, they transform locally interacting robots into cohesive cognitive systems capable of robust, scalable, and adaptive collective intelligence.

## 7. Act and Mission: From Collective Intent to Physical Execution

The Act stage converts collective intent into distributed physical execution. Motion, manipulation, transport, construction, exploration, and environmental modification are not merely outputs of cognition; they alter viewpoints, communication topology, task progress, and environmental state. These changes generate the evidence from which subsequent learning and adaptation occur.

Viewing robot swarms through the lens of mission intelligence provides a more general framework for understanding how collective cognition scales with task complexity. As mission objectives become increasingly sophisticated, swarms must progressively integrate sensing, communication, coordination, learning, memory, and long-term planning. Mission intelligence therefore represents the computational and cognitive capability required for a swarm to transform local observations into coordinated actions that accomplish increasingly difficult objectives.

Mission complexity can be organized into four broad levels. Reactive missions primarily require immediate stimulus-response behaviors with minimal memory or prediction. Cooperative missions demand explicit coordination among multiple robots to accomplish tasks beyond the capability of individual agents. Adaptive missions operate under uncertain, changing environments where learning and continual reconfiguration become essential. Strategic missions extend collective cognition over long temporal and spatial horizons, requiring persistent memory, hierarchical planning, distributed reasoning, and sustained autonomy.

## 7.1. Reactive Missions

Reactive missions represent the simplest level of swarm intelligence. Individual robots rely primarily on local sensing and predefined behavioral rules while maintaining minimal internal state. Collective behavior emerges from repeated local interactions rather than centralized planning, making these systems highly scalable and computationally efficient. Many of the earliest swarm robotics demonstrations fall within this category, including collective aggregation, dispersion, flocking, foraging, and obstacle avoidance, which were inspired by social insects and animal groups[6,10,11,31].

Search missions exemplify reactive swarm intelligence. Instead of exhaustively planning trajectories, robots independently explore unknown environments using local sensing while maintaining loose coordination through collision avoidance or simple communication. Multiple robots naturally divide the search space through stochastic movement and environmental interactions, increasing coverage while reducing redundancy. Random walks, Lévy flights, potential fields, frontier-based exploration, and bio-inspired chemotactic strategies have all demonstrated effective distributed search performance across unknown environments[136,138,148,149].

Coverage problems similarly rely on decentralized decision making. Whether cleaning floors, monitoring crops, disinfecting hospital rooms, or surveying infrastructure, robots continuously adapt their trajectories based on neighboring observations and local occupancy information. Voronoi partitioning, artificial potential fields, consensus algorithms, and distributed optimization allow swarms to achieve nearly complete area coverage while maintaining scalability and robustness to robot failures[110,137,150].

Exploration represents a natural extension of search by incorporating mapping and information gathering. Rather than merely locating targets, exploration missions require robots to maximize information gain while minimizing redundant sensing. Frontier exploration algorithms, occupancy grid mapping, distributed simultaneous localization and mapping (SLAM), and information-theoretic planning enable swarms to collectively construct consistent environmental models despite each robot possessing only partial observations[34,42,151,152]. Recent work combines decentralized mapping with event-triggered communication to reduce bandwidth while preserving map consistency, illustrating how communication efficiency becomes increasingly important even in relatively simple missions[112].

Although reactive missions require relatively modest cognitive capabilities, they establish the fundamental mechanisms upon which more advanced collective intelligence is constructed. Local sensing, decentralized decision making, distributed communication, and emergent coordination remain essential components throughout every subsequent level of mission intelligence.

## 7.2. Cooperative Missions

Cooperative missions introduce explicit interdependence among robots. Individual agents can no longer solve tasks independently because successful completion depends on synchronized actions, shared resources, and coordinated planning. Collective cognition therefore expands beyond local reaction to include negotiation, consensus formation, task allocation, and coordinated execution.

Collective transport represents one of the earliest demonstrations of cooperative swarm behavior. Inspired by ants carrying objects many times larger than themselves, multiple robots jointly manipulate heavy payloads through distributed force generation without centralized control[153,154]. Successful transport requires robots to estimate object dynamics, synchronize pushing or pulling forces, compensate for slippage, and continuously adapt to environmental disturbances. Modern approaches combine decentralized impedance control, force sensing, and distributed optimization to improve transport efficiency while maintaining robustness against robot failures[69].

Manipulation further increases mission complexity by requiring precise physical interaction with objects and coordinated motion among heterogeneous robots. Cooperative manipulation often involves closed-loop perception, shared environmental representations, and continuous communication. Distributed manipulation has been demonstrated using mobile manipulators, aerial manipulators, and heterogeneous robot teams capable of assembling structures or repositioning large objects[9,155]. These systems increasingly integrate vision-language models and learning-based manipulation policies that allow robots to interpret high-level objectives while adapting low-level control strategies.

Construction represents one of the most cognitively demanding cooperative missions. Rather than manipulating isolated objects, construction requires sequencing tasks, allocating resources, monitoring progress, and correcting accumulated errors throughout extended operations. Biological analogies are abundant, particularly termite colonies that collectively construct elaborate nests without centralized supervision[115]. Robotic implementations have demonstrated decentralized brick assembly, modular construction, autonomous fabrication, and collective 3D printing using both ground and aerial robots[156–158]. Construction emphasizes stigmergy, whereby partially completed structures become external memory that guides subsequent robot behavior without explicit communication.

These cooperative missions reveal an important transition in swarm cognition. Rather than merely responding to environmental stimuli, robots begin reasoning about shared goals. Information must be exchanged, integrated, and transformed into coordinated physical actions. Collective cognition therefore becomes increasingly dependent upon communication quality, synchronization, and distributed planning algorithms.

## 7.3. Adaptive Missions

Adaptive missions operate in environments where uncertainty, incomplete information, and changing objectives prevent predefined behaviors from remaining effective throughout mission execution. Swarms must therefore continuously update internal models, learn from experience, recover from failures, and modify collective strategies as environmental conditions evolve.

Disaster response represents one of the most challenging adaptive scenarios. Earthquakes, industrial accidents, floods, wildfires, and collapsed buildings present highly dynamic environments characterized by damaged infrastructure, communication loss, uncertain hazards, and rapidly changing objectives[159,160]. Swarms performing search, mapping, victim localization, and infrastructure assessment must continually reallocate tasks as new information emerges. Multi-agent reinforcement learning, decentralized belief propagation, adaptive communication networks, and distributed Bayesian estimation increasingly enable swarms to coordinate effectively despite severe uncertainty[27,161,162].

Healthcare environments similarly require continual adaptation. Hospital logistics, autonomous disinfection, laboratory automation, rehabilitation robotics, and coordinated delivery systems must safely interact with clinicians and patients while responding to changing priorities and unpredictable human behavior[163,164]. Unlike industrial settings, healthcare environments emphasize safety, explainability, and human supervision. Swarm systems therefore increasingly incorporate human-in-the-loop decision making, semantic communication, and interpretable planning to maintain trust and regulatory compliance.

Agriculture provides another compelling example of adaptive swarm intelligence. Weather conditions, soil moisture, crop growth, pest outbreaks, and terrain characteristics continuously evolve throughout growing seasons[165]. Robot swarms performing precision spraying, harvesting, phenotyping, pollination, and environmental monitoring must dynamically redistribute workloads as environmental conditions change. Learning-based planning, distributed sensing, and predictive crop models enable agricultural swarms to optimize resource utilization while minimizing chemical usage and environmental impact[166–168].

Adaptive missions illustrate the emergence of learning as a central component of swarm cognition. Rather than executing fixed behavioral rules, robot collectives begin constructing predictive models of both their environment and their own collective behavior. Distributed learning, federated learning, graph neural networks, and lifelong learning increasingly allow knowledge acquired by individual robots to propagate throughout entire swarms, accelerating adaptation without centralized training[54,55,61].

## 7.4. Strategic Missions

Strategic missions represent the highest level of mission intelligence, requiring collective cognition over extended temporal and spatial scales. Robots must not only accomplish immediate objectives but also anticipate future events, preserve accumulated knowledge, allocate limited resources over prolonged deployments, and coordinate hierarchical decision making across multiple mission phases.

Persistent monitoring exemplifies long-duration strategic autonomy. Environmental observation, infrastructure inspection, ecological conservation, and smart city monitoring often require months or years of continuous operation[169,170]. Swarms must optimize energy consumption, schedule maintenance, coordinate charging, recover from hardware failures, and preserve long-term situational awareness despite changing environmental conditions. Distributed mission planning therefore incorporates predictive maintenance, adaptive scheduling, and continual learning to maximize operational longevity.

Defense applications introduce additional layers of strategic reasoning. Military swarms must perform reconnaissance, surveillance, electronic warfare, collaborative targeting, logistics support, and distributed sensing while operating under adversarial conditions[171,172]. Communication may be intermittent or deliberately disrupted, requiring resilient decentralized autonomy. Adversarial reasoning, deception detection, resilient networking, and distributed intelligence become essential components of collective cognition. Increasing attention is also being devoted to maintaining meaningful human control, explainable decision making, and compliance with international legal and ethical frameworks governing autonomous systems[173].

Planetary exploration presents perhaps the ultimate test of distributed swarm cognition. Lunar and Martian missions involve extreme communication delays, harsh environments, uncertain terrain, and the absence of continuous human supervision[174,175]. Swarms must independently explore, construct maps, maintain infrastructure, allocate scientific objectives, and recover from failures while operating with limited energy and computational resources. Distributed autonomy substantially increases mission resilience by eliminating single points of failure while enabling simultaneous exploration across geographically separated regions.

Autonomous logistics similarly requires strategic coordination across complex transportation networks. Future logistics ecosystems will likely involve heterogeneous fleets of aerial drones, autonomous ground vehicles, warehouse robots, and maritime platforms working collaboratively across entire supply chains[176,177]. Rather than optimizing isolated routes, swarms must coordinate inventory management, traffic flow, charging infrastructure, weather adaptation, maintenance scheduling, and demand forecasting. Such systems increasingly resemble distributed cognitive infrastructures in which perception, reasoning, planning, and execution occur simultaneously across thousands of interacting autonomous agents.

These strategic missions increasingly benefit from foundation models, world models, and hierarchical multi-agent reasoning. Large language models provide semantic understanding of mission objectives, vision-language models integrate multimodal observations, while learned world models allow robot collectives to predict future environmental evolution before acting[56,57,178]. Rather than replacing traditional distributed algorithms, these AI technologies augment swarm cognition by providing higher-level abstraction, transferable knowledge, and improved decision making under uncertainty.

Overall, mission intelligence provides a unifying perspective that transcends traditional application-specific classifications. As missions progress from reactive to cooperative, adaptive, and ultimately strategic autonomy, swarm cognition evolves from simple local interactions toward sophisticated distributed information processing. This progression mirrors the broader Distributed Swarm Cognition framework developed throughout this review, where sensing, communication, coordination, learning, and adaptation continuously reinforce one another in a closed cognitive loop. Future robot swarms will therefore be distinguished not by the environments in which they operate, but by the complexity of collective reasoning they can sustain. As distributed artificial intelligence, foundation models, embodied learning, and long-term autonomy continue to mature, mission intelligence will become the defining measure of swarm capability, transforming robot collectives from coordinated machines into persistent cognitive systems capable of understanding, planning, and acting across increasingly complex real-world missions.

Across these mission levels, physical execution closes the perception–decision–action pathway and creates new experience. The next chapter examines how that experience is converted into updated representations, policies, interaction rules, and persistent behavioral adaptation.

# 8. Learn and Adapt: Collective Learning and Continual Adaptation

Learning and adaptation play distinct roles in the cognition loop. Learning updates policies, representations, communication strategies, predictive models, or value estimates from accumulated experience. Adaptation converts those updates into persistent changes in behavior, role organization, network use, or mission strategy under changing conditions. A swarm should therefore be described as adaptive only when learned or inferred information causally changes subsequent collective operation.

Learning represents one of the defining transitions from conventional swarm robotics toward distributed swarm cognition. Early robot swarms relied almost exclusively on manually designed behavioral rules, where engineers explicitly specified how individual robots should react to local observations. Although these approaches demonstrated remarkable robustness and scalability, they possessed limited adaptability because the collective behavior remained constrained by predefined heuristics. Modern advances in artificial intelligence are fundamentally changing this paradigm. Instead of programming every interaction explicitly, researchers increasingly seek to enable swarms to acquire behaviors through experience, optimize cooperation over time, develop shared representations of their environment, and collectively reason about previously unseen situations. Learning therefore transforms robot swarms from reactive systems into adaptive cognitive systems capable of continuous improvement.

Unlike centralized robotic systems, learning within a swarm presents unique challenges. Information is fragmented across multiple agents, communication is often intermittent, sensing is local rather than global, and computational resources are distributed throughout the collective. Consequently, learning cannot simply be viewed as running a larger neural network across many robots. Instead, intelligence must emerge through the continual interaction between individual learning, information exchange, physical embodiment, and environmental feedback. This distributed perspective aligns naturally with the Distributed Swarm Cognition framework introduced earlier, in which learning continuously closes the perception-action loop while enabling long-term adaptation.

## 8.1. From Optimization to Learning

Historically, optimization rather than learning dominated swarm robotics. Evolutionary computation provided one of the earliest mechanisms for automatically designing swarm behaviors without requiring explicit programming. Evolutionary algorithms optimize controller parameters through iterative selection, mutation, and recombination, allowing increasingly effective collective behaviors to emerge over successive generations. Genetic algorithms, genetic programming, and neuroevolution have been widely employed to evolve navigation policies, cooperative foraging strategies, formation control, and collective transport behaviors in both simulation and physical robot swarms[11,179–181].

Evolutionary robotics offers several advantages for swarm systems. Because optimization occurs at the population level rather than the individual level, emergent cooperative strategies often arise without direct supervision. Furthermore, evolutionary methods naturally explore diverse behavioral solutions, increasing robustness against environmental uncertainty. Large-scale simulation environments enable thousands of candidate controllers to be evaluated simultaneously before transferring promising policies to physical robots through simulation-to-reality adaptation[182].

Despite these strengths, evolutionary approaches remain computationally expensive and often require extensive offline optimization. Learned behaviors may also struggle to generalize beyond the environments encountered during evolution. These limitations motivated the transition toward online learning approaches capable of continual adaptation during deployment.

## 8.2. Multi-Agent Reinforcement Learning

Multi-agent reinforcement learning (MARL) has emerged as one of the most influential paradigms for enabling adaptive swarm intelligence. Instead of optimizing behaviors before deployment, MARL allows robots to improve policies through interaction with the environment while simultaneously adapting to the behaviors of neighboring agents[12,27,183].

Within swarm robotics, MARL differs fundamentally from conventional reinforcement learning because each robot experiences only a partial view of the environment. Individual decisions therefore depend on incomplete observations, uncertain communication, and continually changing neighboring behaviors. This introduces significant non-stationarity since every agent updates its policy concurrently, causing the learning environment itself to evolve throughout training.

Recent MARL algorithms address these challenges through centralized training with decentralized execution. During training, a centralized critic accesses global information to stabilize optimization, whereas deployed robots rely solely on local sensing and communication[130]. Algorithms such as MADDPG, QMIX, MAPPO, and value decomposition networks have demonstrated significant improvements across cooperative navigation, formation control, distributed exploration, and collective target tracking[130,184–186].

Credit assignment remains one of the principal challenges in MARL. Determining how much each individual robot contributed to a successful collective outcome becomes increasingly difficult as swarm size grows. Difference rewards, counterfactual reasoning, and value decomposition techniques provide promising mechanisms for assigning individual learning signals while preserving cooperative objectives[187].

Another emerging direction involves curriculum learning, where swarms progressively master increasingly difficult tasks. Beginning with simple cooperative behaviors before advancing toward complex missions substantially improves convergence and policy robustness, particularly in large-scale heterogeneous swarms[188].

## 8.3. Graph Neural Networks for Collective Intelligence

Robot swarms naturally form dynamic interaction graphs in which robots represent nodes and communication links define edges. Graph neural networks (GNNs) therefore provide an elegant computational framework for representing distributed swarm cognition[55,123,189,190].

Unlike traditional neural networks, GNNs explicitly model relational information. Each robot repeatedly exchanges latent information with neighboring robots through message passing, allowing local interactions to propagate across the communication graph. After several iterations, each robot develops an internal representation that incorporates information originating from distant members of the swarm while preserving decentralized execution.

This graph-based representation provides several important advantages. First, GNNs naturally accommodate changing swarm sizes because learned message-passing operations are independent of the total number of robots. Second, communication topology can dynamically evolve as robots move throughout the environment. Third, local interactions collectively generate global coordination without requiring centralized control.

Recent studies demonstrate that GNN-based controllers outperform conventional communication architectures across formation maintenance, distributed coverage, collective localization, and cooperative manipulation tasks[123,189–191]. Graph attention mechanisms further improve scalability by enabling robots to selectively prioritize informative neighbors rather than processing all incoming messages equally.

Importantly, GNNs blur the traditional distinction between communication and computation. Information exchange itself becomes a differentiable learning process, allowing communication protocols to evolve jointly with decision-making policies.

## 8.4. Diffusion Policies for Swarm Control

Diffusion models have recently emerged as powerful generative learning frameworks capable of synthesizing complex sequential actions. Although initially developed for image generation, diffusion models increasingly demonstrate remarkable performance in robotic manipulation and motion planning through diffusion policies[192–194].

Rather than directly predicting actions, diffusion policies iteratively refine noisy action trajectories into feasible control sequences. This probabilistic generation process naturally accommodates uncertainty while producing smooth, coordinated robot motions.

For swarm robotics, diffusion policies offer several attractive properties. They generate multiple feasible cooperative trajectories rather than a single deterministic solution, improving robustness when environmental conditions change unexpectedly. Diffusion models can also incorporate physical constraints, collision avoidance, and formation requirements during trajectory generation without explicitly programming these behaviors.

Recent research demonstrates diffusion-based planning for cooperative manipulation, coordinated navigation, multi-robot trajectory optimization, and decentralized motion generation[194–196]. As computational efficiency improves, diffusion policies may become a fundamental component of distributed swarm planning, particularly for highly dynamic environments.

## 8.5. Foundation Models for Robot Swarms

The emergence of foundation models represents one of the most transformative developments in artificial intelligence. Large language models, vision-language models, and multimodal foundation models provide broad prior knowledge acquired from enormous datasets, enabling reasoning capabilities that extend far beyond narrow task-specific learning[29,30,56,57].

Although current foundation models primarily target individual robots, their integration into swarm systems introduces a fundamentally new paradigm. Instead of every robot independently learning every behavior, foundation models provide shared semantic priors that individual robots can specialize using local experience.

Language-based reasoning enables swarms to interpret high-level mission objectives, generate hierarchical task decompositions, and communicate semantic concepts rather than raw sensor measurements. Vision-language models similarly facilitate shared scene understanding, object recognition, and multimodal perception across heterogeneous robot teams.

Foundation models also promote transfer learning across tasks. Knowledge acquired during warehouse logistics may accelerate disaster response, environmental monitoring, or agricultural inspection through shared representations rather than retraining from scratch.

However, deploying large models across distributed swarms introduces substantial computational and communication challenges. Edge deployment requires model compression, parameter sharing, distributed inference, and adaptive computation to satisfy stringent energy and latency constraints[16]. Consequently, future swarm systems will likely employ hierarchical architectures in which lightweight edge models operate locally while more capable cloud or edge servers provide periodic high-level cognitive support.

## 8.6. World Models and Predictive Swarms

Intelligent behavior depends not only on reacting to current observations but also on predicting future outcomes. World models provide internal representations that simulate environmental dynamics, enabling agents to evaluate potential actions before executing them[178,197,198].

Within robot swarms, world models extend beyond individual prediction toward collective forecasting. Each robot contributes local observations that collectively construct predictive models describing terrain evolution, obstacle motion, resource availability, and neighboring behaviors.

Shared predictive models substantially improve planning efficiency because robots can anticipate environmental changes instead of merely responding after they occur. Predictive cognition also enables proactive coordination, allowing robots to redistribute tasks, reorganize formations, or allocate resources before failures occur.

Learning accurate world models across distributed systems remains challenging because observations originate from numerous heterogeneous sensors with varying uncertainty. Nevertheless, recent advances in latent dynamics modeling, probabilistic state estimation, and self-supervised representation learning suggest promising directions toward scalable collective prediction[197,198].

## 8.7. Swarm Memory and Distributed Reasoning

Learning requires memory. While biological swarms rely on collective memory embedded within individuals, pheromone trails, nests, or environmental modifications, robot swarms increasingly require computational mechanisms for storing, retrieving, and updating shared knowledge over extended periods[47].

Swarm memory extends beyond maintaining internal robot states. Information may be distributed across communication networks, environmental maps, cloud infrastructure, or physical stigmergic modifications. Individual robots contribute observations that collectively construct persistent representations of the environment, enabling future robots to benefit from accumulated experience.

Distributed memory further enables long-duration missions involving continual exploration and adaptation. Robots entering the swarm need not learn entirely from scratch because prior experience remains embedded within the collective knowledge base. Similarly, robots that fail or leave the swarm do not necessarily erase accumulated knowledge, increasing resilience against individual failures.

Beyond memory lies distributed reasoning. Rather than treating robots as independent decision makers, distributed reasoning considers cognition itself as an emergent property arising from interactions among multiple intelligent agents. Information propagates through the swarm, hypotheses are continuously refined by multiple observers, conflicting evidence is reconciled collectively, and decisions emerge through iterative consensus.

Distributed reasoning shares conceptual similarities with collective intelligence observed in human organizations, scientific communities, and biological societies. Rather than maximizing individual intelligence, the objective becomes maximizing the cognitive capability of the entire collective.

## 8.8. Continual Adaptation in Distributed Robot Swarms

Collective learning becomes cognitively consequential when it changes future group behavior. Policy updates may alter local action selection, learned communication may change which information is transmitted, and predictive models may support anticipatory task allocation or formation reconfiguration. These mechanisms connect accumulated experience to the next iteration of sensing, coordination, and action.

Continual adaptation further requires the swarm to retain useful knowledge while accommodating environmental change, agent replacement, hardware heterogeneity, and evolving objectives. Relevant evidence includes transfer to unseen conditions, recovery after distribution shifts or failures, sustained improvement over long missions, and controlled forgetting rather than performance gains confined to a training scenario.

Robot swarms may evolve from systems that merely coordinate behavior into distributed cognitive organisms capable of understanding complex environments, anticipating future events, explaining their decisions, and autonomously expanding their collective knowledge. Such capabilities define the next frontier of Distributed Swarm Cognition.

# 9. Robustness and Trustworthy Robot Swarms

As robot swarms transition from laboratory demonstrations to deployment in critical infrastructure, healthcare, environmental monitoring, disaster response, logistics, and defense, robustness becomes as important as intelligence. A swarm capable of sophisticated collective behavior but unable to tolerate failures, withstand malicious attacks, or guarantee safe operation cannot be trusted in real-world environments. Unlike centralized robotic systems, swarm robotics inherently distributes sensing, computation, and decision making across numerous agents. This distributed architecture provides natural redundancy but also introduces new vulnerabilities, including communication failures, cascading faults, inconsistent local observations, cyber-attacks, and unpredictable emergent behaviors. Consequently, trustworthy swarm robotics extends beyond improving task performance. It requires designing systems that continue operating safely, reliably, and efficiently despite uncertainty, failures, adversarial interference, and resource limitations. Within the Distributed Swarm Cognition framework, robustness is therefore not a separate capability but an emergent property resulting from resilient perception, communication, coordination, learning, and embodiment operating collectively under uncertainty.

## 9.1. Fault Tolerance Through Distributed Cognition

One of the defining advantages of swarm systems is the absence of a single point of failure. Biological colonies routinely lose individual members while maintaining colony-level functionality, and swarm robotics adopts the same principle through decentralized control. Rather than relying on one controller or communication hub, each robot contributes partial information and local decisions that collectively generate global behavior. Consequently, failure of individual robots often causes graceful performance degradation instead of catastrophic mission failure.

Fault tolerance can arise at multiple levels. Hardware failures include actuator breakdowns, sensor degradation, battery depletion, and mechanical damage. Communication failures result from packet loss, interference, or intermittent connectivity. Software failures include localization errors, mapping inconsistencies, planner failures, or synchronization faults. Environmental failures may involve blocked paths, flooding, smoke, or terrain collapse. A robust swarm must simultaneously detect, isolate, and compensate for these heterogeneous failures while maintaining mission objectives.

Distributed consensus algorithms provide an important mechanism for fault tolerance. When neighbouring robots disagree because one robot produces erroneous measurements, robust consensus methods, such as the weighted-Mean Subsequence Reduced (W-MSR) algorithm can mitigate the influence of outliers and support convergence under appropriate network and fault assumptions. Other Byzantine fault-tolerant consensus methods can also support correct operation even when some robots behave maliciously or unpredictably, under appropriate fault and network assumptions. Although these algorithms may introduce additional communication or computational overhead, they provide stronger guarantees for mission-critical operations where unreliable agents cannot simply be ignored[49,121].

Task allocation also contributes to robustness. Modern market-based and auction-based allocation methods continuously redistribute unfinished tasks whenever robots become unavailable. Instead of assigning permanent responsibilities, adaptive allocation maintains mission continuity by exploiting redundancy among remaining robots. Similar mechanisms have been demonstrated in collective transport, warehouse automation, and autonomous exploration, where dynamic reassignment minimizes productivity losses after individual failures[14,36].

Fault diagnosis itself has become increasingly decentralized. Rather than relying on centralized health monitoring, neighbouring robots can collectively evaluate abnormal motion, communication delays, inconsistent sensing, or unexpected energy consumption to identify malfunctioning teammates. Such distributed diagnostics reduce dependence on infrastructure while enabling continuous monitoring throughout the mission.

## 9.2. Cybersecurity and Adversarial Threats

The increasing connectivity of robotic swarms also expands their cyber-attack surface. Future swarms will communicate through wireless networks, cloud services, edge computing platforms, and collaborative artificial intelligence systems, creating numerous opportunities for malicious interference. Unlike isolated industrial robots, swarm systems continuously exchange information, making cyber resilience an essential component of trustworthy autonomy.

Communication spoofing represents one of the most direct threats. An attacker may impersonate legitimate robots by broadcasting false localization information, fabricated sensor observations, or incorrect task assignments. Since many decentralized algorithms assume honest information exchange, even a few compromised robots can distort collective decision making if authentication mechanisms are absent[199,200].

Jamming attacks degrade communication by overwhelming wireless channels. Although decentralized swarms often tolerate temporary packet losses, prolonged jamming can fragment communication networks, preventing consensus, cooperative localization, or coordinated task execution. Adaptive networking strategies, including multi-hop routing, frequency hopping, event-triggered communication, and topology reconfiguration, improve resilience against such disruptions[199].

False data injection presents another significant challenge. Instead of disrupting communication entirely, attackers manipulate selected observations to bias swarm behavior gradually. Examples include forged obstacle maps, incorrect target locations, or manipulated environmental measurements. Because these attacks resemble normal sensing uncertainty, they are often considerably more difficult to detect than complete communication failures.

Machine learning introduces additional vulnerabilities. Deep neural networks supporting perception, semantic communication, or distributed reasoning may be susceptible to adversarial examples. Small perturbations that remain imperceptible to humans can cause significant errors in object recognition, navigation, or cooperative planning. Similarly, reinforcement learning policies may exhibit unexpected behaviors when operating outside their training distributions, creating new attack vectors against adaptive swarm intelligence[201,202].

Emerging research therefore integrates cybersecurity directly into swarm architectures through authenticated communication, secure distributed ledgers, trust management, anomaly detection, encrypted coordination, and resilient network protocols. Rather than assuming benign environments, trustworthy swarms increasingly adopt zero-trust principles in which every communication, observation, and decision must be continuously validated.

## 9.3. Resilience Under Dynamic and Uncertain Environments

Robustness extends beyond component failures to encompass the ability to recover from unexpected environmental changes. Real-world environments rarely remain static. Weather conditions change rapidly, obstacles move unpredictably, communication quality fluctuates, and mission objectives may evolve over time. Resilience therefore measures how effectively a swarm adapts to disturbances while preserving acceptable performance.

Biological systems demonstrate resilience through continuous adaptation rather than fixed planning. Ant colonies dynamically reroute around damaged trails, while bee colonies redistribute labor according to colony demands. Inspired by these behaviors, robotic swarms increasingly employ adaptive coordination strategies that continuously reorganize formations, redistribute sensing resources, and modify communication topology according to environmental conditions[11].

Morphological diversity also improves resilience. Heterogeneous swarms containing aerial, ground, and underwater robots can compensate for failures affecting one modality. For example, aerial robots may continue surveillance when ground robots become trapped, while ground robots perform detailed inspection once aerial vehicles identify regions of interest. Functional diversity therefore increases overall mission survivability compared with homogeneous teams.

Learning-based adaptation further enhances resilience. Multi-agent reinforcement learning enables robots to modify coordination policies after repeated environmental interactions, while lifelong learning continuously updates internal models throughout deployment. Federated learning further supports resilience by allowing robots to share model improvements without transmitting raw sensor data, reducing communication demands while improving collective adaptation[54,161].

Importantly, resilience should not be interpreted as merely recovering after failures. Instead, resilient swarms anticipate disruptions through predictive monitoring, estimate future risks, and proactively reconfigure behavior before performance deteriorates significantly. This transition from reactive recovery toward predictive adaptation represents an important direction for future swarm cognition.

## 9.4. Formal Verification and Explainable Swarm Behavior

As swarm robotics enters safety-critical applications, empirical testing alone becomes insufficient for guaranteeing reliable behavior. The enormous number of possible interactions among hundreds or thousands of robots makes exhaustive experimentation practically impossible. Formal verification therefore provides mathematical guarantees regarding correctness, safety, and mission completion.

Model checking has become one of the most widely investigated verification techniques. Swarm behaviors are represented as finite-state systems or probabilistic transition models, allowing verification of properties such as collision avoidance, task completion, communication consistency, and deadlock freedom. Temporal logic specifications further enable verification of sequential mission requirements, including ensuring that hazardous regions are never entered before environmental inspection is completed[203].

Probabilistic verification extends these approaches by explicitly modeling uncertainty arising from sensing noise, communication delays, and stochastic robot behavior. Rather than proving deterministic correctness, probabilistic methods estimate the likelihood that safety constraints remain satisfied under uncertain operating conditions.

Verification becomes substantially more difficult when machine learning components are integrated into swarm cognition. Neural networks often lack transparent decision boundaries, making formal analysis considerably more challenging than traditional rule-based controllers. Consequently, researchers increasingly investigate neural network verification, runtime monitoring, safety shields, and hybrid architectures combining verified controllers with adaptive learning modules[204].

Explainability complements formal verification by enabling human operators to understand collective decisions. Rather than interpreting individual neural network activations, explainable swarm intelligence seeks to identify why a group selected a particular formation, redistributed tasks, or modified exploration strategies. Such transparency becomes particularly important for healthcare, emergency response, and defense applications where human oversight remains legally and ethically necessary.

## 9.5. Safety and Human Trust

Trustworthy autonomy ultimately depends on maintaining human confidence that swarm behavior remains predictable, controllable, and aligned with mission objectives. Safety therefore encompasses both physical safety and cognitive trust between humans and autonomous collectives.

Physical safety involves collision avoidance, safe navigation, reliable manipulation, and protection of surrounding humans and infrastructure. Distributed collision avoidance algorithms combine local sensing with collective prediction to maintain safe separation even under dense swarm operations. Barrier certificates, control-theoretic safety filters, and constrained optimization approaches increasingly provide formal guarantees that robots remain within safe operating boundaries while pursuing mission objectives[205].

Human supervision introduces an additional dimension of safety. Rather than controlling every robot individually, operators increasingly supervise swarm-level objectives through adjustable autonomy. High-level mission commands are translated into decentralized local behaviors while allowing human intervention whenever unexpected situations arise. Shared autonomy therefore combines the scalability of swarm intelligence with the accountability of human oversight.

Trust also depends on behavioral predictability. Humans generally accept autonomous systems whose responses remain understandable and consistent, even if they are imperfect. Conversely, highly intelligent systems exhibiting unpredictable emergent behaviors may reduce operator confidence despite superior technical performance. Future swarm interfaces must therefore communicate swarm intent, uncertainty, confidence, and anticipated actions in ways that support effective human situational awareness.

## 9.6. Scalability and Energy-Aware Robustness

Scalability represents one of the original motivations for swarm robotics. Ideally, increasing the number of robots should proportionally improve sensing coverage, exploration speed, or task efficiency without introducing excessive computational or communication burdens. In practice, however, scalability often conflicts with robustness because larger swarms increase communication complexity, coordination overhead, and energy consumption.

Communication complexity provides one example. Fully connected communication architectures scale poorly because the number of communication links increases quadratically with swarm size. Consequently, large swarms increasingly employ sparse interaction networks, local neighborhoods, event-triggered communication, and adaptive topology management to maintain scalability while preserving collective performance[119].

Energy is another fundamental constraint affecting robustness. Limited battery capacity restricts sensing, communication, computation, and mobility simultaneously. Individual robots experiencing energy depletion may become unavailable during critical mission phases, reducing collective capability. Energy-aware coordination therefore integrates battery state directly into task allocation, routing, and formation planning. Robots with higher remaining energy may assume communication relay roles or perform computationally demanding tasks, while energy-limited robots conserve resources until recharge opportunities become available.

Recent advances also explore collective energy management. Swarms can cooperatively schedule charging, share wireless energy transfer infrastructure, redistribute workloads according to remaining battery capacity, or exploit environmental energy harvesting. Such collective resource optimization transforms energy management from an individual constraint into a distributed cognitive process affecting overall mission longevity.

Future ultra-large swarms containing thousands of robots will likely require hierarchical architectures in which local clusters maintain decentralized autonomy while exchanging summarized information through higher-level coordination layers. This hierarchical organization reduces communication complexity without sacrificing distributed robustness, enabling large-scale autonomous ecosystems that remain resilient despite uncertainty, failures, and resource constraints.

Ultimately, robustness and trustworthiness are not isolated design objectives but foundational properties of distributed swarm cognition. Fault tolerance, cybersecurity, resilience, verification, safety, scalability, and energy management collectively determine whether intelligent swarms can transition from promising research platforms to dependable autonomous systems operating safely alongside humans in complex real-world environments.

# 10. Towards General Swarm Cognition

General swarm cognition is treated here as an integration and generalization objective, not as an additional component of the cognition loop. It concerns whether the complete loop can transfer across tasks, environments, team compositions, and embodiments while maintaining calibrated uncertainty, safe behavior, and verifiable performance.

## 10.1 From Specialized Swarms to General Swarm Cognition

Swarm robotics has progressed from implementing narrowly defined collective behaviors toward enabling increasingly sophisticated forms of distributed intelligence. Early robotic swarms were designed around predefined rules for aggregation, flocking, foraging, coverage, and collective transport, with individual robots executing relatively simple reactive controllers that produced desirable macroscopic behaviors through local interactions[10,11,119]. Recent advances in artificial intelligence, embodied learning, large-scale perception, and distributed computation, however, suggest that future robot swarms may evolve beyond specialized task executors into adaptive cognitive systems capable of reasoning, planning, learning, and collaborating across diverse environments and missions.

This emerging paradigm can be described as general swarm cognition. Unlike conventional swarm intelligence, which primarily studies how simple local interactions generate emergent behaviors, general swarm cognition focuses on how distributed groups of embodied agents collectively acquire, represent, reason over, and update knowledge about both themselves and their environment. Intelligence no longer resides solely within individual robots but becomes an emergent property of the collective cognitive architecture.

The Distributed Swarm Cognition framework introduced earlier in this review naturally extends toward this vision. Environmental observations continuously influence distributed sensing. Collective perception builds shared representations that support communication, coordination, action, learning, and adaptation. Each cycle refines the swarm's internal understanding of the environment, producing progressively richer cognitive models rather than merely generating coordinated behaviors. In this perspective, the swarm resembles a distributed brain whose individual robots function as mobile sensory, computational, and actuation modules.

General swarm cognition differs fundamentally from traditional multi-agent artificial intelligence. Conventional multi-agent systems often assume relatively static communication networks, centralized training, or fixed task assignments. Future robot swarms must instead operate under severe communication constraints, partial observability, uncertain dynamics, changing team composition, hardware failures, and continuous environmental evolution.

Consequently, cognition must remain decentralized, scalable, and robust while supporting continual adaptation throughout prolonged missions.

Recent developments in foundation models, multimodal reasoning, world models, and distributed learning provide many of the algorithmic building blocks necessary for this transition[18,28,30,54,197]. Rather than replacing classical swarm algorithms, these methods complement them by introducing semantic reasoning, long-term memory, generalized knowledge transfer, and predictive planning. Together they point toward robotic collectives that exhibit increasingly general cognitive capabilities across diverse tasks instead of relying on application-specific control policies.

## 10.2 Foundation Model Swarms

Foundation models have transformed natural language processing, computer vision, speech recognition, and increasingly robotics by learning transferable representations from extremely large and diverse datasets[18,28,30]. Their success raises an important question for swarm robotics: can similar models become the cognitive backbone of distributed robot collectives?

Instead of each robot maintaining an independent task-specific controller, future swarms may share common foundation models that encode generalized knowledge about navigation, manipulation, communication, physical interactions, and environmental dynamics. Individual robots would specialize these shared representations using local observations while continually contributing new experiences back to the collective knowledge base.

Several architectural possibilities are emerging. One approach deploys compact foundation models onboard each robot using efficient edge inference, allowing local reasoning even under communication constraints. Another employs hierarchical architectures in which lightweight onboard models cooperate with larger edge or cloud-based models whenever connectivity permits. Hybrid cognitive architectures may dynamically partition reasoning between onboard processors and external infrastructure according to computational resources, latency requirements, and mission urgency.

Shared pretrained representations also facilitate transfer learning across heterogeneous robotic platforms[206]. Knowledge acquired by aerial robots during large-scale exploration may subsequently improve navigation for ground robots entering the same environment. Manipulation strategies learned by industrial robotic platforms may inform disaster-response robots facing structurally similar interaction problems. This collective transfer of experience significantly improves sample efficiency compared with training individual robotic systems independently.

Recent advances in vision-language-action (VLA) models demonstrate that large multimodal models can directly generate robotic actions from visual observations and natural language instructions[57,114]. Extending these capabilities to multi-robot settings enables swarms to interpret high-level mission objectives while autonomously decomposing complex tasks into coordinated distributed behaviors. Rather than explicitly programming every behavioral rule, operators may specify mission intent, constraints, and objectives using natural language, allowing the swarm to synthesize appropriate cooperative strategies.

The principal challenge lies in balancing the generalization capabilities of large foundation models with the computational efficiency required for real-time swarm deployment. Model compression, adaptive computation, sparse activation, knowledge distillation, and edge-oriented architectures will therefore become increasingly important research directions.

## 10.3 LLM-Enabled Coordination

Large language models (LLMs) provide capabilities extending beyond text generation. They increasingly function as reasoning engines capable of planning, tool use, hierarchical decomposition, and structured decision making[207]. These capabilities offer new opportunities for coordinating large robot collectives.

Language provides an abstraction layer that allows robots with different sensing modalities and hardware capabilities to communicate semantic information rather than raw measurements. Instead of transmitting entire sensor streams, robots may exchange compact descriptions such as "north corridor blocked," "victim detected near collapsed stairwell," or "battery reserve insufficient for return." Such semantic communication substantially reduces bandwidth while preserving mission-relevant information.

LLMs also facilitate hierarchical planning. High-level objectives generated by human operators can be translated into distributed task plans that individual robots further refine using local optimization. Intermediate plans remain interpretable to both humans and machines, improving transparency during mission execution.

Multi-agent LLM research has demonstrated that groups of language agents can debate, critique, negotiate, and collaboratively solve problems more effectively than isolated agents[207,208]. Analogous mechanisms may enable robot swarms to perform distributed planning through structured negotiation, consensus building, and collaborative reasoning. Individual robots may assume specialized cognitive roles, including exploration, mapping, logistics, communication, or fault diagnosis, while exchanging structured reasoning rather than only numerical state variables.

Natural language also improves human-swarm interaction. Operators can query swarm reasoning, request explanations for specific decisions, revise mission objectives, or introduce new constraints during deployment. Explainable dialogue becomes increasingly valuable in safety-critical domains including disaster response, healthcare logistics, infrastructure inspection, and defense.

Despite these advantages, integrating LLMs into robot swarms presents substantial challenges. Hallucinated reasoning, excessive computational demands, inconsistent responses, limited temporal grounding, and vulnerability to adversarial prompts remain significant obstacles[30,207]. Robust verification mechanisms and safety filters must therefore accompany language-based coordination before deployment in high-consequence environments.

## 10.4 Shared World Models

General intelligence requires not only perception but also predictive understanding of the world. World models aim to construct internal representations that capture the dynamics governing interactions between agents and their environments[178,197]. These models allow systems to simulate future outcomes before executing physical actions.

For robot swarms, world models become inherently distributed. Individual robots contribute complementary observations from different viewpoints, sensing modalities, and temporal perspectives. Collective fusion produces richer environmental representations than any individual robot could construct independently.

Shared world models encompass geometric maps, semantic scene understanding, dynamic obstacle prediction, environmental uncertainty, resource availability, communication quality, and anticipated future states. Rather than maintaining independent local maps, swarm members continuously synchronize their probabilistic understanding of the environment while accounting for uncertainty and incomplete observations.

Predictive simulation becomes particularly valuable in rapidly changing environments. During wildfire monitoring, for example, swarms may forecast fire propagation using environmental observations collected across multiple locations. Disaster-response robots may estimate structural collapse probabilities before entering damaged buildings. Agricultural swarms may anticipate crop stress development by combining multispectral imaging, weather forecasts, and soil measurements.

The emergence of latent world models trained through self-supervised learning further expands these capabilities. Instead of explicitly modeling every environmental variable, learned latent representations encode complex system dynamics directly from experience[197]. Such representations support planning, imagination, counterfactual reasoning, and policy optimization with significantly improved sample efficiency.

Maintaining globally consistent world models across thousands of distributed robots remains computationally challenging. Future research must therefore investigate hierarchical memory structures, probabilistic synchronization, semantic compression, and adaptive information sharing that preserve consistency without overwhelming communication networks.

## 10.5 Self-Improving Swarms

A defining characteristic of general intelligence is continual improvement through accumulated experience. Future robot swarms will likely evolve from fixed behavioral systems into lifelong learning collectives that continuously refine their collective capabilities.

Each mission generates valuable experience regarding environmental dynamics, successful coordination strategies, hardware failures, communication bottlenecks, and human interactions. Rather than discarding these experiences after task completion, future swarms may aggregate them into continuously expanding collective knowledge repositories.

Federated learning provides one mechanism for distributed model improvement while preserving decentralized operation[54]. Individual robots update local models using mission-specific experiences before periodically contributing parameter updates to shared global representations. This strategy reduces communication requirements while enabling continual collective improvement.

Continual learning further enables swarms to adapt without catastrophic forgetting. Instead of retraining entire systems whenever new environments are encountered, cognitive architectures progressively incorporate novel knowledge while preserving previously acquired capabilities.

Meta-learning extends this concept by allowing swarms to learn how to learn. After experiencing numerous missions, robot collectives gradually identify learning strategies that accelerate adaptation to unfamiliar tasks. Such capabilities become particularly valuable for long-duration deployments in planetary exploration, deep-sea operations, and autonomous infrastructure maintenance where human supervision remains limited.

Collective memory also extends beyond neural network parameters. Experience databases, semantic knowledge graphs, procedural libraries, and validated behavioral policies may collectively form long-term swarm memory supporting increasingly sophisticated reasoning across successive deployments.

## 10.6 Robot Societies

As swarm capabilities mature, interactions among robots will increasingly resemble organized societies rather than temporary task groups. Biological societies demonstrate sophisticated mechanisms for specialization, cooperation, communication, conflict resolution, collective memory, and adaptation across multiple organizational levels[20].

Future robot societies may exhibit dynamic division of labor in which specialized functional roles emerge according to mission demands rather than predefined assignments. Some robots may become long-term infrastructure builders, while others specialize in exploration, transportation, maintenance, communication relay, or environmental monitoring. Roles may continuously evolve as robots gain experience, lose capabilities, or encounter changing operational requirements.

Social norms may similarly emerge within robot collectives. Distributed protocols governing resource sharing, communication etiquette, cooperative assistance, conflict resolution, and ethical behavior could enhance long-term stability in large autonomous populations.

Trust will become another important societal mechanism. Robots may estimate the reliability of teammates based on historical performance, sensor accuracy, energy availability, communication consistency, and hardware health. Trust-aware coordination improves robustness when operating under uncertainty or partial failures.

Economic concepts may also become relevant. Resource allocation, task bidding, distributed markets, and incentive mechanisms have already demonstrated promise in multi-agent systems. Extending these principles toward persistent robot societies may enable efficient allocation of computational resources, energy, communication bandwidth, and physical labor across very large collectives.

## 10.7 Swarm Digital Twins

Digital twins are increasingly used to model complex physical systems through continuously synchronized virtual representations[209]. Extending this concept to swarm robotics creates powerful opportunities for predictive monitoring, simulation, verification, and optimization.

A swarm digital twin maintains a continuously updated virtual representation of every robot, communication network, environmental condition, mission objective, and system health indicator. Real-time synchronization enables operators to evaluate alternative strategies before physical deployment while identifying emerging risks.

Digital twins also support predictive maintenance by monitoring battery degradation, actuator wear, sensor calibration drift, and communication reliability. Machine learning models operating within the digital twin may forecast component failures before they occur, allowing proactive reconfiguration of the swarm.

Perhaps more importantly, digital twins enable accelerated collective learning. Thousands of hypothetical mission scenarios can be simulated virtually before transferring validated policies into physical deployments through sim-to-real adaptation. The digital twin thereby becomes an essential component of continual swarm cognition rather than merely a visualization tool.

As robot societies expand toward thousands or even millions of agents, scalable digital twins will become indispensable for maintaining situational awareness, validating safety constraints, and supporting trustworthy autonomous operation.

## 10.8 Collective Consciousness and Open Scientific Challenges

The notion of collective consciousness frequently appears in discussions of swarm intelligence but remains scientifically controversial. Current robotic swarms do not possess consciousness in the philosophical or neuroscientific sense. Instead, they exhibit distributed information processing that produces coherent collective behavior without centralized awareness.

Nevertheless, increasing cognitive integration raises interesting scientific questions regarding the emergence of collective representations. As robots continuously share memories, predictive models, semantic knowledge, and coordinated reasoning, the collective may develop increasingly unified internal representations of mission objectives and environmental states. These shared cognitive states should not be interpreted as consciousness but rather as distributed computational structures supporting coordinated decision making.

Achieving general swarm cognition requires overcoming numerous scientific challenges. Scalable distributed learning remains difficult under bandwidth limitations and heterogeneous hardware. World models must maintain consistency despite incomplete observations and dynamic environments. Foundation models require substantial reductions in computational complexity before large-scale onboard deployment becomes practical. Trustworthy reasoning demands rigorous verification of AI-generated plans, particularly when language models influence safety-critical decisions. Privacy-preserving knowledge sharing, secure communication, adversarial robustness, explainability, ethical governance, and formal verification remain open research priorities.

Benchmarking also requires significant attention. Existing swarm benchmarks primarily evaluate navigation, coverage, or task completion efficiency. General swarm cognition will require new evaluation metrics that quantify collective reasoning, knowledge transfer, semantic communication, adaptability, continual learning, predictive planning, resilience, and human collaboration across diverse mission domains.

**Table 1.** Open Research Challenges toward General Swarm Cognition. Major scientific and engineering challenges that must be addressed to transition from task-specific robot swarms to general-purpose distributed cognitive systems capable of robust perception, reasoning, learning, adaptation, trustworthy autonomy, and long-term operation in complex real-world environments.

| Research Direction | Current Limitations | Desired Capability | Emerging Technologies | Key Open Research Questions |
| --- | --- | --- | --- | --- |
| **Collective Perception** | Local observations are fragmented and often inconsistent | Shared semantic understanding of dynamic environments | Multimodal sensor fusion, semantic communication, Vision-Language Models (VLMs), shared world models | How can hundreds of robots construct and maintain a consistent, real-time world model under uncertainty? |
| **Distributed Reasoning** | Most swarms rely on reactive or task-specific policies | Multi-step collective reasoning and autonomous planning | Large Language Models (LLMs), neuro-symbolic AI, distributed inference | How can reasoning be distributed efficiently without centralized computation? |
| **Lifelong Learning** | Models are typically trained offline and degrade in new environments | Continuous adaptation through experience without catastrophic forgetting | Continual learning, federated learning, online MARL, self-supervised learning | How can swarms learn continuously while maintaining stability and safety? |
| **Heterogeneous Swarms** | Limited interoperability among different robot types | Seamless collaboration across aerial, ground, marine, underwater, soft, and microrobots | Cross-embodiment foundation models, adaptive task allocation, standardized interfaces | How can diverse embodiments share knowledge and coordinate effectively? |
| **Trustworthy Swarms** | Verification and validation remain difficult for large decentralized systems | Explainable, verifiable, secure, and safe collective autonomy | Formal verification, explainable AI, runtime monitoring, cybersecurity | How can safety and reliability be guaranteed in large adaptive swarms? |
| **Persistent Autonomy** | Limited by energy, maintenance, and communication constraints | Long-duration autonomous operation with minimal human intervention | Energy-aware planning, autonomous charging, self-maintenance, adaptive networking | How can swarms remain operational for weeks or months in remote environments? |
| **Human–Swarm Collaboration** | Human supervision is often cumbersome and unintuitive | Natural, efficient, and trustworthy human-swarm interaction | Natural language interfaces, multimodal AI, mixed-initiative planning, digital twins | How can humans supervise and collaborate with hundreds of robots through intuitive interactions? |
| **General Swarm Cognition** | Existing systems remain domain-specific and task-oriented | General-purpose robot collectives capable of perception, reasoning, learning, and adaptation across diverse missions | Foundation models, shared world models, distributed cognition, cognitive architectures | What principles are required for truly general, scalable, and autonomous swarm cognition? |

Ultimately, the progression from reactive swarm behaviors toward distributed cognitive ecosystems represents one of the most significant future directions in robotics. Rather than viewing robot swarms as collections of independent autonomous agents, future research increasingly conceptualizes them as integrated cognitive systems that continuously perceive, reason, learn, adapt, and evolve. This perspective unifies developments in embodied intelligence, distributed artificial intelligence, foundation models, world models, and lifelong learning within a common framework that may define the next generation of autonomous collective systems.

## 11. Conclusion

This review proposes the concept of distributed swarm cognition and develops a framework explaining how collective cognition emerges through interactions among robots and their environment. The main conclusions are as follows:

(1) From Swarm Intelligence to Distributed Swarm Cognition. Swarm robotics has progressed from a discipline primarily concerned with the emergence of collective behaviors to one increasingly focused on the mechanisms of distributed information processing that enable robust, adaptive, and intelligent robot collectives. Early research established that relatively simple local interaction rules could produce complex global behaviors such as aggregation, flocking, collective transport, and foraging without centralized control[6,10,11,31]. These studies demonstrated the power of emergence but generally treated intelligence as an indirect consequence of decentralized coordination. As sensing capabilities, communication technologies, onboard computation, and machine learning algorithms have matured, robot swarms have evolved into distributed cognitive systems capable of collectively perceiving, interpreting, learning from, and responding to dynamic environments[18,32,119,163,210].

This review has developed Distributed Swarm Cognition as a unifying conceptual framework for understanding this evolution. Rather than viewing a swarm as a collection of independent robots executing predefined behaviors, the framework interprets the swarm as a distributed cognitive organism whose intelligence continuously emerges through interactions among embodiment, sensing, communication, coordination, learning, adaptation, and the surrounding environment. Collective intelligence therefore becomes an ongoing information processing cycle that transforms distributed observations into coordinated action while continuously updating shared knowledge through experience.

The proposed swarm cognition loop captures this perspective by integrating environmental perception, embodied interaction, distributed sensing, information exchange, cooperative decision making, collective action, learning, and adaptation into a continuous closed-loop process. Every stage both consumes and generates information that influences subsequent stages, producing an adaptive system capable of operating under uncertainty, recovering from failures, and improving over time. This systems-level viewpoint unifies many previously disconnected research areas, including swarm intelligence, multi-agent systems, embodied intelligence, distributed artificial intelligence, and robot learning, into a coherent theoretical foundation.

(2) The Future of Robot Collectives. The next generation of robot swarms will likely be characterized by increasing heterogeneity, autonomy, and cognitive sophistication. Future collectives will no longer consist of identical robots performing homogeneous tasks. Instead, they will comprise diverse teams of aerial, terrestrial, marine, underwater, soft, and microscopic robots, each contributing complementary sensing, mobility, manipulation, and computational capabilities. Such heterogeneous ecosystems will enable simultaneous operation across multiple physical domains while exploiting the strengths of different robotic embodiments[1,8,211].

Learning will become an increasingly central component of swarm intelligence. Advances in multi-agent reinforcement learning, graph neural networks, world models, diffusion policies, and large foundation models are enabling robots to acquire reusable knowledge from both simulation and real-world experience[27,57,189,212,213]. Rather than programming behaviors manually, future swarms may develop shared representations of tasks, environments, and objectives that generalize across missions. Collective memory could allow knowledge acquired by one subset of robots to benefit the entire swarm, enabling continual improvement over extended deployments.

Communication is also expected to evolve beyond the transmission of low-level state information toward semantic exchanges that convey goals, intentions, uncertainty, and environmental understanding. Coupled with adaptive communication policies, distributed reasoning, and shared world models, semantic communication could substantially reduce bandwidth requirements while improving collective situational awareness[19,101]. These developments may eventually allow robot collectives to coordinate using abstract concepts instead of predefined behavioral rules, supporting more flexible responses to unforeseen situations.

As swarms become increasingly capable, ensuring their safety, robustness, and trustworthiness will become equally important. Formal verification, explainable decision making, resilient communication architectures, cybersecurity, and human oversight must develop alongside increasing autonomy to ensure that large robot collectives remain predictable, accountable, and aligned with mission objectives[214–216]. Future swarm intelligence will therefore require advances not only in algorithms but also in system engineering, verification methodologies, and regulatory frameworks.

(3) Toward General-Purpose Autonomous Ecosystems. Perhaps the most significant long-term implication of Distributed Swarm Cognition is the possibility of general-purpose autonomous ecosystems. Instead of designing independent robotic solutions for individual applications, future research may focus on developing persistent robotic societies capable of performing diverse missions while continuously learning from their environments and from one another.

Such ecosystems may resemble natural biological collectives in which specialization, cooperation, adaptation, and resource sharing emerge over extended periods rather than being explicitly programmed. Persistent environmental monitoring, autonomous logistics, precision agriculture, infrastructure inspection, disaster response, planetary exploration, and healthcare assistance may all be supported by interconnected robot populations that share knowledge through cloud-edge architectures, digital twins, and distributed learning infrastructures[15,164,209,217]. Individual robots may enter and leave the collective while preserving accumulated experience within a continuously evolving swarm knowledge base.

Foundation models are likely to accelerate this transition by providing reusable representations that bridge perception, reasoning, planning, communication, and control across diverse robotic platforms. Combined with distributed world models and continual learning, these models may enable swarms to transfer knowledge between missions, adapt to unfamiliar environments with minimal retraining, and coordinate across heterogeneous hardware platforms. Rather than optimizing isolated behaviors, future systems may optimize collective cognition itself.

Despite this promising trajectory, several grand scientific challenges remain unresolved. A comprehensive mathematical theory of distributed cognition has yet to emerge. Scalable methods for integrating symbolic reasoning with distributed learning remain immature. Efficient lifelong learning under severe communication and energy constraints continues to be difficult. Furthermore, understanding how collective intelligence scales with swarm size, embodiment diversity, environmental complexity, and communication limitations remains an open research question. Addressing these challenges will require close collaboration among robotics, artificial intelligence, neuroscience, biology, network science, control theory, cognitive science, and human-computer interaction.

Ultimately, the future of swarm robotics extends beyond constructing larger robot teams or developing more sophisticated coordination algorithms. The broader objective is to create autonomous collectives that perceive their environment collaboratively, reason over distributed information, learn continuously from shared experience, adapt robustly to uncertainty, and cooperate safely with humans. Distributed Swarm Cognition offers a comprehensive framework for pursuing this vision by shifting the emphasis from emergent behavior alone to the complete cognitive lifecycle that underpins collective intelligence. As advances in embodied artificial intelligence, foundation models, distributed learning, semantic communication, and adaptive control continue to converge, robot swarms may evolve into persistent autonomous ecosystems capable of addressing societal challenges at scales that remain beyond the capabilities of individual robots. The transition from swarm intelligence to distributed swarm cognition therefore represents not merely an incremental advance in robotics but a broader conceptual shift toward understanding and engineering collective intelligence as a distributed, embodied, and continually evolving cognitive process.

## Acknowledgements

This work was supported by the National Research Foundation under the Weather Science Research Programme (NRF000577-01).

During the preparation of this manuscript, the authors used Google Gemini and ChatGPT to assist with the initial structural outline and to improve readability, grammar, and language clarity. The authors subsequently reviewed, fact-checked, and edited the content and take full responsibility for the final manuscript.

## Data Availability Statement

Data sharing is not applicable to this review article because no new data are created or analyzed.

## References

1. Chung SJ, Paranjape AA, Dames P, Shen S, Kumar V. A survey on aerial swarm robotics. IEEE Transactions on Robotics. 2018;34(4):837–855.
2. Dunbabin M, Marques L. Robots for environmental monitoring: Significant advancements and applications. IEEE Robot Autom Mag. 2012;19(1):24–39.
3. Seeley TD. Honeybee Democracy. Princeton University Press; 2010.
4. Couzin ID, Krause J. Self-organization and collective behavior in vertebrates. Adv Study Behav. 2003;32:1–75.
5. Camazine S, Deneubourg JL, Franks NR, Sneyd J, Theraulaz G, Bonabeau E. Self-Organization in Biological Systems. Princeton University Press; 2001.
6. Bonabeau E, Dorigo M, Theraulaz G. Swarm Intelligence: From Natural to Artificial Systems. Oxford University Press; 1999.
7. Kennedy J, Eberhart RC. Swarm Intelligence. Morgan Kaufmann; 2001.
8. Rubenstein M, Cornejo A, Nagpal R. Programmable self-assembly in a thousand-robot swarm. Science. 2014;345(6198):795–799.

9. Werfel J, Petersen K, Nagpal R. Designing collective behavior in termite-inspired robot construction. Science. 2014;343:754–758.

10. Şahin E. Swarm robotics: From sources of inspiration to domains of application. In: Swarm Robotics. Lecture Notes in Computer Science. Vol. 3342. Springer; 2005. pp. 10–20.

11. Brambilla M, Ferrante E, Birattari M, Dorigo M. Swarm robotics: A review from the swarm engineering perspective. Swarm Intelligence. 2013;7(1):1–41. https://doi.org/10.1007/s11721-012-0075-2.

12. Gronauer S, Diepold K. Multi-agent deep reinforcement learning: A survey. Artificial Intelligence Review. 2022;55:895–943.

13. Cieslewski T, Choudhary S, Scaramuzza D. Data-efficient decentralized visual SLAM. Proc ICRA. 2018.

14. Gerkey BP, Matarić MJ. A formal analysis and taxonomy of task allocation in multi-robot systems. International Journal of Robotics Research. 2004;23(9):939–954.

15. Kehoe B, Patil S, Abbeel P, Goldberg K. A survey of research on cloud robotics and automation. IEEE Transactions on Automation Science and Engineering. 2015;12(2):398–409. https://doi.org/10.1109/TASE.2014.2376492.

16. Zhou Z, Chen X, Li E, Zeng L, Luo K, Zhang J. Edge intelligence: Paving the last mile of artificial intelligence with edge computing. Proceedings of the IEEE. 2019;107(8):1738–1762. https://doi.org/10.1109/JPROC.2019.2918951.

17. Pfeifer R, Lungarella M, Iida F. Self-organization, embodiment, and biologically inspired robotics. Science. 2007;318:1088–1093.

18. Firoozi R, Tucker J, Tian S, et al. Foundation models in robotics: Applications, challenges, and the future. International Journal of Robotics Research. 2025;44(5):701–739. https://doi.org/10.1177/02783649241281508.

19. Xie H, Qin Z, Li GY, Juang BHF. Deep learning enabled semantic communication systems. IEEE Trans Signal Process. 2021;69:2663–2675.

20. Sumpter DJT. Collective Animal Behavior. Princeton University Press; 2010.

21. Dorigo M, Maniezzo V, Colorni A. Ant system: Optimization by a colony of cooperating agents. IEEE Trans Syst Man Cybern B. 1996;26(1):29–41.

22. Kennedy J, Eberhart R. Particle swarm optimization. Proc IEEE International Conference on Neural Networks. 1995:1942–1948.

23. Pfeifer R, Bongard J. How the Body Shapes the Way We Think. MIT Press; 2006.

24. Brooks RA. Intelligence without representation. Artificial Intelligence. 1991;47:139–159.

25. Heylighen F. Stigmergy as a universal coordination mechanism. Cognitive Systems Research. 2016;38:4–13.

26. Wooldridge M. An Introduction to MultiAgent Systems. 2nd ed. Wiley; 2009.

27. Busoniu L, Babuska R, De Schutter B. A comprehensive survey of multi-agent reinforcement learning. IEEE Trans Syst Man Cybern C. 2008;38(2):156–172.

28. Brown TB, et al. Language models are few-shot learners. Advances in Neural Information Processing Systems. 2020;33:1877–1901.

29. OpenAI. GPT-4 Technical Report. arXiv. 2023.

30. Bommasani R, Hudson DA, Adeli E, et al. On the opportunities and risks of foundation models. arXiv:2108.07258. 2021.

31. Beni G, Wang J. Swarm intelligence in cellular robotic systems. Proceedings of NATO Advanced Workshop on Robots and Biological Systems. 1989.

32. Dorigo M, Birattari M, Brambilla M. Swarm robotics. Scholarpedia. 2014;9:1463.

33. Dudek G, Jenkin M. Computational Principles of Mobile Robotics. 2nd ed. Cambridge University Press; 2010.

34. Thrun S, Burgard W, Fox D. Probabilistic Robotics. MIT Press; 2005.

35. Tmušić, Goran & Manfreda, Salvatore & Aasen et al. (2020). Current Practices in UAS-based Environmental Monitoring. Remote Sensing. 12. 1001. 10.3390/rs12061001.

36. Parker LE. Alliance: An architecture for fault tolerant multirobot cooperation. IEEE Transactions on Robotics and Automation. 1998;14:220–240.

37. Hoffmann M, et al. The implications of embodiment for behavior and cognition. Artificial Life. 2010.

38. Rus D, Tolley MT. Design, fabrication and control of soft robots. Nature. 2015;521:467–475.

39. Bagchi MJ, Nair SB, Das PK. On a dynamic and decentralized energy-aware technique for multi-robot task allocation. Robotics and Autonomous Systems. 2024;180:104762. https://doi.org/10.1016/j.robot.2024.104762.

40. Shi W, Dustdar S. The promise of edge computing. Computer. 2016;49:78–81.

41. Rekleitis I, Dudek G, Milios E. Multi-robot exploration. Springer Tracts in Advanced Robotics. 2004.

42. Cadena C, et al. Past, present, and future of simultaneous localization and mapping. IEEE Transactions on Robotics. 2016;32:1309–1332.

43. Cunningham A, Paluri M, Dellaert F. DDF-SAM: Fully distributed SLAM using constrained factor graphs. Proc IEEE/RSJ IROS. 2010:3025–3030. https://doi.org/10.1109/IROS.2010.5652875

44. Chen X, et al. ScanNet: Richly annotated 3D reconstructions of indoor scenes. CVPR. 2017.

45. Cao YU, Fukunaga AS, Kahng A. Cooperative mobile robotics. Autonomous Robots. 1997;4:7–27.

46. Bekmezci I, Sahingoz OK, Temel Ş. Flying ad hoc networks. Ad Hoc Networks. 2013;11:1254–1270.

47. Garnier S, Gautrais J, Theraulaz G. The biological principles of swarm intelligence. Swarm Intelligence. 2007;1:3–31.

48. Dimarogonas DV, Johansson KH. Event-triggered cooperative control. IEEE CDC. 2009.

49. Olfati-Saber R, Fax JA, Murray RM. Consensus and cooperation in networked multi-agent systems. Proceedings of the IEEE. 2007;95:215–233.

50. Ren W, Beard RW. Distributed Consensus in Multi-Vehicle Cooperative Control. Springer; 2008.

51. Zavlanos MM, Spesivtsev L, Pappas GJ. Task allocation using distributed auctions. IEEE ICRA. 2008.

52. Groß R, Dorigo M. Transport of an object by six pre-attached robots interacting via physical links. IEEE ICRA. 2004.

53. Sutton RS, Barto AG. Reinforcement Learning: An Introduction. 2nd ed. MIT Press; 2018.

54. McMahan HB, et al. Communication-efficient learning of deep networks from decentralized data. AISTATS. 2017.

55. Scarselli F, Gori M, Tsoi AC, Hagenbuchner M, Monfardini G. The graph neural network model. IEEE Trans Neural Netw. 2009;20(1):61–80.

56. Reed S, et al. A generalist agent. Transactions on Machine Learning Research. 2022.

57. Brohan A, et al. RT-2: Vision-Language-Action Models Transfer Web Knowledge to Robotic Control. arXiv:2307.15818. 2023.

58. Christensen AL, O'Grady R, Dorigo M. From fireflies to fault-tolerant robot swarms. IEEE Transactions on Evolutionary Computation. 2009.

59. Yim M, et al. Modular self-reconfigurable robot systems. IEEE Robotics & Automation Magazine. 2007;14:43–52.

60. Kim S, Laschi C, Trimmer B. Soft robotics. Trends in Biotechnology. 2013;31:287–294.

61. Parisi GI, et al. Continual lifelong learning with neural networks. Neural Networks. 2019;113:54–71.

62. Mondada F, Bonani M, Raemy X, et al. The e-puck, a robot designed for education in engineering. Proceedings of the 9th Conference on Autonomous Robot Systems and Competitions. 2009.

63. Khepera robot platform documentation. K-Team SA.

64. Fierro R, Lewis FL. Control of a nonholonomic mobile robot: Backstepping kinematics into dynamics. Journal of Robotic Systems. 1997;14(3):149–163.

65. Howard A. Multi-robot simultaneous localization and mapping using particle filters. Int J Robot Res. 2006;25:1243–1256.

66. Fox D, Burgard W, Thrun S. Collaborative multi-robot exploration. Autonomous Robots. 2006;21:1–18.

67. Groß R, Dorigo M. Towards group transport by swarms of robots. Int J Bio-Inspired Computation. 2009;1:1–13.

68. Lee T, Leok M, McClamroch NH. Geometric tracking control of a quadrotor UAV on SE(3). In: Proceedings of the 49th IEEE Conference on Decision and Control; 2010. pp. 5420–5425. https://doi.org/10.1109/CDC.2010.5717652.

69. Michael N, Fink J, Kumar V. Cooperative manipulation and transportation with aerial robots. Autonomous Robots. 2011;30:73–86.

70. Ollero A, Merino L. Control and perception techniques for aerial robotics. Annu Rev Control. 2004;28:167–178.

71. Floreano D, Wood RJ. Science, technology and the future of small autonomous drones. Nature. 2015;521:460–466.

72. Mozaffari M, Saad W, Bennis M, Debbah M. Mobile unmanned aerial vehicles for wireless networks. IEEE Commun Surv Tutor. 2019;21:2334–2360.

73. Zeng Y, Zhang R, Lim TJ. Wireless communications with unmanned aerial vehicles. IEEE Commun Mag. 2016;54:36–42.

74. Manley JE. Unmanned surface vehicles. J Ocean Technol. 2008;3:11–25.

75. Fossen TI. Handbook of Marine Craft Hydrodynamics and Motion Control. 2nd ed. Wiley; 2021. https://doi.org/10.1002/9781119575016.

76. Leonard NE, Paley DA, Davis RE, et al. Coordinated control of an underwater glider fleet. Proc IEEE. 2010;98:984–1001.

77. Smith RN, Das J, Hine G, et al. Persistent ocean monitoring with underwater gliders. Int J Robot Res. 2011;30:1477–1498.

78. Akyildiz IF, Pompili D, Melodia T. Underwater acoustic sensor networks. Ad Hoc Networks. 2005;3:257–279.

79. Chitre M, Shahabudeen S, Stojanovic M. Underwater acoustic communications and networking. IEEE Oceans. 2008.

80. Paull L, Saeedi S, Seto M, Li H. AUV navigation and localization. IEEE J Oceanic Eng. 2014;39:131–149.

81. Stojanovic M. Underwater wireless communications. IEEE Commun Mag. 2009;47:84–89.

82. Laschi C, Mazzolai B, Cianchetti M. Soft robotics. Adv Sci. 2016;3:1500248.

83. Shepherd RF, Ilievski F, Choi W, et al. Multigait soft robot. Proc Natl Acad Sci USA. 2011;108:20400–20403.

84. Wehner M, Truby RL, Fitzgerald DJ, et al. An integrated design and fabrication strategy for entirely soft autonomous robots. Nature. 2016;536:451–455.

85. Preston DJ, Rothemund P, Jiang H, et al. Digital logic for soft devices. Sci Robot. 2019;4:eaaw5496.

86. Purcell EM. Life at low Reynolds number. Am J Phys. 1977;45:3–11.

87. Nelson BJ, Kaliakatsos IK, Abbott JJ. Microrobots for minimally invasive medicine. Annu Rev Biomed Eng. 2010;12:55–85.

88. Sitti M. Miniature soft robots. Nature Reviews Materials. 2018;3:74–75.

89. Li J, de Ávila BEF, Gao W, Zhang L, Wang J. Micro/nanorobots for biomedicine. Sci Robot. 2017;2:eaam6431.

90. Parker LE. Current state of the art in distributed autonomous mobile robotics. Distributed Autonomous Robotic Systems. 2000.

91. Schranz M, Umlauft M, Sende M, Elmenreich W. Swarm robotic behaviors and current applications. Front Robot AI. 2020;7:36.

92. Anastasi G, Conti M, Di Francesco M, Passarella A. Energy conservation in wireless sensor networks. Ad Hoc Networks. 2009;7:537–568.

93. Kurs A, Karalis A, Moffatt R, et al. Wireless power transfer via strongly coupled magnetic resonances. Science. 2007;317:83–86.

94. McEvoy MA, Correll N. Materials that couple sensing, actuation, computation and communication. Science. 2015;347:1261689.

95. Collins S, Ruina A, Tedrake R, Wisse M. Efficient bipedal robots based on passive-dynamic walkers. Science. 2005 Feb 18;307(5712):1082-5. doi: 10.1126/science.1107799. PMID: 15718465.

96. Rubenstein M, Ahler C, Nagpal R. Kilobot: A low-cost scalable robot system for collective behaviors. IEEE ICRA. 2012.

97. Olfati-Saber R. Distributed Kalman filtering for sensor networks. Proc IEEE CDC. 2007.

98. Battistelli G, Chisci L. Kullback-Leibler average, consensus on probability densities, and distributed state estimation with guaranteed stability. Automatica. 2014;50(3):707–718.

99. Hu, Yue, et al. "Where2comm: Communication-efficient collaborative perception via spatial confidence maps." *Advances in neural information processing systems* 35 (2022): 4874-4886.

100. Foerster J, Assael IA, de Freitas N, Whiteson S. Learning to communicate with deep multi-agent reinforcement learning. Advances in Neural Information Processing Systems. 2016;29.

101. Gündüz D, Qin M, Aguerri IE, Dhillon HS, Yang Z, Yener A, Wong K-K, Chae C-B. Beyond transmitting bits: Context, semantics, and task-oriented communications. IEEE Journal on Selected Areas in Communications. 2023;41(1):5–41. https://doi.org/10.1109/JSAC.2022.3223408.

102. Tokekar P, Hook JV, Mulla D, Isler V. Sensor planning for a symbiotic UAV and UGV system for precision agriculture. IEEE Trans Robot. 2016;32(6):1498–1511.

103. Tan Y, Zheng ZY. Research advance in swarm robotics. Defence Technology. 2013;9(1):18–39.

104. Julier SJ, Uhlmann JK. A non-divergent estimation algorithm in the presence of unknown correlations. Proc ACC. 1997.

105. Durrant-Whyte H, Henderson T. Multisensor data fusion. In: Springer Handbook of Robotics. Springer; 2016.

106. Zhou J, Cui G, Hu S, et al. Graph neural networks: A review of methods and applications. AI Open. 2020;1:57–81.

107. Roumeliotis SI, Bekey GA. Distributed multirobot localization. IEEE Trans Robot Autom. 2002;18(5):781–795.

108. Franchi A, Oriolo G, Stegagno P. Mutual localization in multi-robot systems using anonymous relative measurements. Int J Robot Res. 2013;32(11):1302–1322.

109. Rosinol, Antoni, et al. "Kimera: From SLAM to spatial perception with 3D dynamic scene graphs." *The International Journal of Robotics Research* 40.12-14 (2021): 1510-1546.

110. Bullo F, Cortés J, Martínez S. Distributed Control of Robotic Networks. Princeton University Press; 2009.

111. Mesbahi M, Egerstedt M. Graph Theoretic Methods in Multiagent Networks. Princeton University Press; 2010.

112. Dimarogonas DV, Frazzoli E, Johansson KH. Distributed event-triggered control for multi-agent systems. IEEE Trans Autom Control. 2012;57(5):1291–1297.

113. Strinati EC, Barbarossa S, Gonzalez-Jimenez J, et al. 6G: The next frontier. IEEE Veh Technol Mag. 2019;14(3):42–50.

114. D. Driess et al., "PaLM-E: An Embodied Multimodal Language Model," ICML, 2023.

115. Theraulaz G, Bonabeau E. A brief history of stigmergy. Artif Life. 1999;5(2):97–116.

116. Payton D, Daily M, Estowski R, Howard M, Lee C. Pheromone robotics. Autonomous Robots. 2001;11(3):319–324.

117. Yan Z, Jouandeau N, Cherif AA. A survey and analysis of multi-robot coordination. Int J Adv Robot Syst. 2013;10:399.

118. Liu F, Cui Y, Masouros C, et al. Integrated sensing and communications: Toward dual-functional wireless networks for 6G. IEEE J Sel Areas Commun. 2022;40(6):1728–1767.

119. Hamann H. Swarm Robotics: A Formal Approach. Springer; 2018.

120. Cortés J. Finite-time convergent gradient flows with applications to network consensus. Automatica. 2006;42:1993–2000.

121. LeBlanc HJ, Zhang H, Koutsoukos XD, Sundaram S. Resilient asymptotic consensus in robust networks. IEEE Journal on Selected Areas in Communications. 2013;31(4):766–781.

122. Ren W. Multi-vehicle consensus with a time-varying reference state. Systems & Control Letters. 2007;56:474–483.

123. Tolstaya E, Gama F, Paulos J, et al. Learning decentralized controllers for robot swarms with graph neural networks. Conference on Robot Learning (CoRL). 2020.

124. Valentini G, Hamann H, Dorigo M. Efficient decision-making in robot swarms using best-of-n problems. Swarm Intelligence. 2017;11:155–184.

125. Parker CA, Zhang H. Cooperative decision-making in decentralized multiple-robot systems: The best-of-N problem. IEEE/ASME Transactions on Mechatronics. 2009;14(2):240–251.

126. Reina A, Valentini G, Fernández-Oto C, Dorigo M, Trianni V. A design pattern for decentralised decision making. PLoS ONE. 2015;10:e0140950.

127. Valentini G, Ferrante E, Dorigo M. The best-of-n problem in robot swarms: Formalization, state of the art, and novel perspectives. Frontiers in Robotics and AI. 2017;4:9. https://doi.org/10.3389/frobt.2017.00009.

128. Dias MB, Zlot R, Kalra N, Stentz A. Market-based multirobot coordination. Proceedings of the IEEE. 2006;94(7):1257–1270.

129. Korsah GA, Stentz A, Dias MB. A comprehensive taxonomy for multi-robot task allocation. International Journal of Robotics Research. 2013;32:1495–1512.

130. Lowe R, et al. Multi-agent actor-critic for mixed cooperative-competitive environments. NeurIPS. 2017.

131. Zhu, Changxi, Mehdi Dastani, and Shihan Wang. "A survey of multi-agent deep reinforcement learning with communication." *arXiv preprint arXiv:2203.08975* (2022).

132. Oh KK, Park MC, Ahn HS. A survey of multi-agent formation control. Automatica. 2015;53:424–440.

133. Reynolds CW. Flocks, herds, and schools: A distributed behavioral model. SIGGRAPH. 1987.

134. Anderson BDO, Yu C, Fidan B, Hendrickx JM. Rigid graph control architectures. IEEE Control Systems Magazine. 2008;28:48–63.

135. Hüttenrauch M, Šošić A, Neumann G. Deep reinforcement learning for swarm systems. Journal of Machine Learning Research. 2019;20(54):1–31.

136. Gage DW. Command control for many-robot systems. Proceedings of the Nineteenth Annual AUVS Technical Symposium. 1992.

137. Cortés J, Martínez S, Karatas T, Bullo F. Coverage control for mobile sensing networks. IEEE Transactions on Robotics and Automation. 2004;20(2):243–255.

138. Howard A, Matarić MJ, Sukhatme GS. Mobile sensor network deployment using potential fields. Distributed Autonomous Robotic Systems. 2002.

139. Bourgault F, Furukawa T, Durrant-Whyte HF. Coordinated decentralized search using Bayesian information updates. IEEE Transactions on Robotics. 2004;20:66–75.

140. Nedić A, Ozdaglar A, Parrilo PA. Constrained consensus and optimization in multi-agent networks. IEEE Transactions on Automatic Control. 2010;55:922–938.

141. Boyd S, Parikh N, Chu E, Peleato B, Eckstein J. Distributed optimization and statistical learning via ADMM. Foundations and Trends in Machine Learning. 2011;3:1–122.

142. Yuan D, Ling Q, Yin W. On the convergence of decentralized gradient descent. SIAM Journal on Optimization. 2016;26:1835–1854.

143. Colledanchise M, Ögren P. Behavior Trees in Robotics and AI. CRC Press; 2018.

144. Goodrich MA, Schultz AC. Human-robot interaction: A survey. Foundations and Trends in Human-Computer Interaction. 2007;1:203–275.

145. Kolling A, Walker P, Chakraborty N, et al. Human interaction with robot swarms. IEEE Transactions on Human-Machine Systems. 2016;46(1):9–26.

146. Abbass HA, Scholz J, Reid DJ. Foundations of trusted autonomy. Springer. 2018.

147. Chen JY, Barnes MJ. Human-agent teaming for multirobot control. IEEE Intelligent Systems. 2014;29(2):82–89.

148. Viswanathan GM, da Luz MGE, Raposo EP, Stanley HE. The Physics of Foraging. Cambridge University Press; 2011.

149. Ferrante E, Turgut AE, Huepe C, Stranieri A, Pinciroli C, Dorigo M. Self-organized flocking with a mobile robot swarm. Swarm Intelligence. 2012;6:163–209.

150. Schwager M, Rus D, Slotine JJ. Decentralized, adaptive coverage control for networked robots. International Journal of Robotics Research. 2009;28:357–375.

151. Yamauchi B. Frontier-based exploration using multiple robots. Proceedings of the Second International Conference on Autonomous Agents. 1998.

152. Elfes A. Occupancy grids: A stochastic spatial representation for active robot perception. Proceedings of the Sixth Conference on Uncertainty in AI. 1990.

153. Kube CR, Bonabeau E. Cooperative transport by ants and robots. Robotics and Autonomous Systems. 2000;30:85–101.

154. Groß R, Dorigo M. Cooperative transport of objects of different shapes and sizes. Proceedings of ANTS. 2008.

155. Petersen KH, Nagpal R, Werfel J. TERMES: An autonomous robotic system for three-dimensional collective construction. Robotics: Science and Systems. 2011.

156. Lindsey Q, Mellinger D, Kumar V. Construction with quadrotor teams. Autonomous Robots. 2012;33:323–336.

157. Augugliaro F, et al. Flight assembled architecture. IEEE Control Systems Magazine. 2014;34:46–64.

158. Napp N, Nagpal R. Distributed construction with robot collectives. Proceedings of the IEEE. 2014;102:147–158.

159. Murphy RR. Disaster Robotics. MIT Press; 2014.

160. Tadokoro S. Rescue Robotics. Springer; 2009.

161. Busoniu, Lucian & Babuska, Robert & De Schutter, Bart. (2010). Multi-agent Reinforcement Learning: An Overview. 10.1007/978-3-642-14435-6_7.

162. Nguyen, Thanh & Nguyen, Ngoc Duy & Nahavandi, Saeid. (2020). Deep Reinforcement Learning for Multiagent Systems: A Review of Challenges, Solutions, and Applications. IEEE Transactions on Cybernetics. 50. 3826-3839. 10.1109/TCYB.2020.2977374.

163. Yang GZ, Bellingham J, Dupont PE, et al. The grand challenges of science robotics. Science Robotics. 2018;3:eaar7650.

164. Yang GZ, J Nelson B, Murphy RR, Choset H, Christensen H, H Collins S, Dario P, Goldberg K, Ikuta K, Jacobstein N, Kragic D, Taylor RH, McNutt M. Combating COVID-19-The role of robotics in managing public health and infectious diseases. Sci Robot. 2020 Mar 25;5(40):eabb5589. doi: 10.1126/scirobotics.abb5589. PMID: 33022599.

165. Shamshiri RR, et al. Research and development in agricultural robotics. Information Processing in Agriculture. 2018;5:1–30.

166. Duckett T, et al. Agricultural robotics: The future of robotic agriculture. arXiv. 2018.

167. Blackmore S, Stout W, Wang M, Runov B. Robotic agriculture. Precision Agriculture. 2005.

168. Bechar A, Vigneault C. Agricultural robots for field operations. Biosystems Engineering. 2016;149:94–111.

169. Corke P, et al. Environmental wireless sensor and robot networks. Field and Service Robotics. 2010.

170. Tokekar P, et al. Sensor planning for persistent monitoring. IEEE Robotics & Automation Magazine. 2016;23:49–58.

171. Kott A, Alberts DS, Wang C. Autonomous Intelligent Cyber Defense Agent. Springer; 2018.

172. Defense Science Board. The Role of Autonomy in DoD Systems. U.S. Department of Defense; 2012.

173. Scharre P. Army of None. W.W. Norton; 2018.

174. Ellery A. Planetary Rovers: Robotic Exploration of the Solar System. Springer; 2016. https://doi.org/10.1007/978-3-642-03259-2.

175. Bajracharya M, Maimone MW, Helmick D. Autonomy for Mars rovers: Past, present, and future. Computer. 2008;41(12):44–50. https://doi.org/10.1109/MC.2008.479.

176. Boysen N, Fedtke S, Schwerdfeger S. Last-mile delivery concepts. European Journal of Operational Research. 2021;293:405–438.

177. Dorling K, Heinrichs J, Messier GG, Magierowski S. Vehicle routing problems for drone delivery. IEEE Transactions on Systems, Man, and Cybernetics. 2017;47:70–85.

178. Ha D, Schmidhuber J. World models. NeurIPS. 2018.

179. Nolfi S, Floreano D. Evolutionary Robotics: The Biology, Intelligence, and Technology of Self-Organizing Machines. MIT Press; 2000.

180. Trianni V. Evolutionary Swarm Robotics. Springer; 2008.

181. Doncieux S, Bredeche N, Mouret JB, Eiben AE. Evolutionary robotics: what, why, and where to. Front Robot AI. 2015;2:4.

182. Jakobi N. Evolutionary robotics and the radical envelope-of-noise hypothesis. Adaptive Behavior. 1997;6:325–368.

183. Zhang K, Yang Z, Basar T. Multi-agent reinforcement learning: a selective overview of theories and algorithms. Handbook of Reinforcement Learning and Control. 2021.

184. Rashid T, Samvelyan M, Schroeder C, et al. QMIX: monotonic value function factorisation for deep multi-agent reinforcement learning. ICML. 2018.

185. Yu C, Velu A, Vinitsky E, et al. The surprising effectiveness of PPO in cooperative multi-agent games. NeurIPS Datasets and Benchmarks. 2022.

186. Sunehag P, Lever G, Gruslys A, et al. Value-decomposition networks for cooperative multi-agent learning. AAMAS. 2018.

187. Foerster JN, Farquhar G, Afouras T, et al. Counterfactual multi-agent policy gradients. AAAI. 2018.

188. Narvekar S, Peng B, Leonetti M, et al. Curriculum learning for reinforcement learning domains: a framework and survey. JMLR. 2020;21:1–50.

189. Battaglia PW, Hamrick JB, Bapst V, et al. Relational inductive biases, deep learning, and graph networks. arXiv. 2018.

190. Li Q, Gama F, Ribeiro A. Graph neural networks for decentralized controllers. ICRA. 2021.

191. Prorok A. Graph neural networks in swarm systems. Nature Machine Intelligence. 2021;3:930–931.

192. Janner M, Du Y, Tenenbaum JB, Levine S. Planning with diffusion for flexible behavior synthesis. ICML. 2022.

193. Chi C, Feng S, Du Y, et al. Diffusion policy: visuomotor policy learning via action diffusion. RSS. 2023.

194. Ajay A, Du Y, Gupta A, Tenenbaum JB, Jaakkola TS, Agrawal P. Is conditional generative modeling all you need for decision-making? International Conference on Learning Representations. 2023.

195. Shaoul, Y., Mishani, I., Vats, S., Li, J., & Likhachev, M. Multi-robot motion planning with diffusion models. In *International Conference on Learning Representations(iclr)*. 2025

196. He C, Sznaier Camps G, Liu X, Schwager M, Sartoretti G. Latent Theory of Mind: A decentralized diffusion architecture for cooperative manipulation. Conference on Robot Learning. 2025.

197. Hafner, D., Pasukonis, J., Ba, J. *et al.* Mastering diverse control tasks through world models. *Nature* **640**, 647–653 (2025). https://doi.org/10.1038/s41586-025-08744-2.

198. LeCun Y. A path towards autonomous machine intelligence. OpenReview. 2022.

199. P. -Y. Kong, "A Survey of Cyberattack Countermeasures for Unmanned Aerial Vehicles," in *IEEE Access*, vol. 9, pp. 148244-148263, 2021, doi: 10.1109/ACCESS.2021.3124996

200. Fawzi H, Tabuada P, Diggavi S. Secure estimation and control for cyber-physical systems under adversarial attacks. IEEE Transactions on Automatic Control. 2014;59(6):1454–1467. https://doi.org/10.1109/TAC.2014.2303233.

201. Goodfellow, I. J., Shlens, J., & Szegedy, C. (2015). Explaining and harnessing adversarial examples. International Conference on Learning Representations (ICLR).

202. Huang, S., Papernot, N., Goodfellow, I., Duan, Y., & Abbeel, P. (2017). Adversarial attacks on neural network policies. International Conference on Learning Representations Workshop.

203. Dixon, C., Winfield, A. F. T., Fisher, M., & Zeng, C. (2012). Towards temporal verification of swarm robotic systems. *Robotics and Autonomous Systems*, *60*(11), 1429-1441. https://doi.org/10.1016/j.robot.2012.03.003

204. Huang, X., Kwiatkowska, M., Wang, S., & Wu, M. (2017). Safety verification of deep neural networks. International Conference on Computer Aided Verification, 3–29.

205. Ames, A. D., Xu, X., Grizzle, J. W., & Tabuada, P. (2017). Control barrier function based quadratic programs for safety critical systems. IEEE Transactions on Automatic Control, 62(8), 3861–3876.

206. Open X-Embodiment Collaboration. Open X-Embodiment: Robotic learning datasets and RT-X models. Proc ICRA. 2024.

207. Zhao WX, Zhou K, Li J, et al. A Survey of Large Language Models. *Frontiers of Computer Science*. 2026;20(12):2012627. https://doi.org/10.1007/s11704-026-60308-3.

208. Du, Yilun & Li, Shuang & Torralba, Antonio & Tenenbaum, Joshua & Mordatch, Igor. (2023). Improving Factuality and Reasoning in Language Models through Multiagent Debate. 10.48550/arXiv.2305.14325.

209. Fuller A, Fan Z, Day C, Barlow C. Digital twin: Enabling technologies, challenges and open research. IEEE Access. 2020;8:108952–108971.

210. Trianni V, Campo A. Fundamental collective behaviors in swarm robotics. In: Springer Handbook of Robotics. Springer; 2016.

211. Gross R, Dorigo M. Evolution of solitary and group transport behaviors for autonomous robots capable of self-assembling. Adaptive Behavior. 2008;16:285–305.

212. Albrecht SV, Christianos F, Schäfer L. Multi-Agent Reinforcement Learning: Foundations and Modern Approaches. MIT Press; 2024.

213. Hafner D, Lillicrap T, Ba J, Norouzi M. Dream to control: Learning behaviors by latent imagination. ICLR. 2020.

214. Winfield AFT, Jirotka M. Ethical governance is essential to building trust in robotics and artificial intelligence systems. Philosophical Transactions of the Royal Society A. 2018;376:20180085.

215. Kress-Gazit H, Fainekos G, Pappas GJ. Temporal logic-based reactive mission and motion planning. IEEE Transactions on Robotics. 2009;25(6):1370–1381.

216. Khaitan SK, McCalley JD. Design techniques and applications of cyberphysical systems: A survey. IEEE Systems Journal. 2015;9(2):350–365.

217. Parker LE. Distributed intelligence: Overview of the field and its application in multi-robot systems. Journal of Physical Agents. 2008;2(1):5–14.